\documentclass[11pt]{article}

\usepackage[preprint]{acl}

\usepackage{times}
\usepackage{latexsym}

\usepackage[T1]{fontenc}

\usepackage[utf8]{inputenc}

\usepackage{microtype}

\usepackage{inconsolata}

\usepackage{graphicx}
\usepackage{amsmath}
\usepackage{amssymb} 
\usepackage{booktabs}
\usepackage{tabularx}
\usepackage{mathtools}
\usepackage{colortbl} 
\usepackage{arydshln}
\usepackage{multirow} 
\usepackage{stfloats}
\usepackage[figuresright]{rotating}
\usepackage{float}
\usepackage{placeins}
\usepackage{url}
\usepackage{listings}
\usepackage[ruled,vlined,linesnumbered]{algorithm2e}
\usepackage{xcolor}
\definecolor{autosummqmshade}{HTML}{EDF3F8}
\lstdefinestyle{prompt}{
  basicstyle=\ttfamily\footnotesize\selectfont,
  breaklines=true,
  breakatwhitespace=true,
  columns=fullflexible,
  keepspaces=true,
  showstringspaces=false,
  commentstyle=\color{gray!70},
  aboveskip=0pt,
  belowskip=0pt,
  backgroundcolor=\color{gray!10},
  frame=single,
  framerule=0.4pt,
  framesep=4pt,
  rulecolor=\color{gray!40}
}
\usepackage{CJKutf8}
\SetKwProg{Procedure}{procedure}{}{end}
\SetKw{Return}{return}
\SetKwComment{Comment}{$\triangleright$\ }{}

\newcommand{\zhname}[1]{\begin{CJK}{UTF8}{gbsn}#1\end{CJK}}

\def\code#1{\texttt{#1}}

\title{Towards Multidimensional Span-Level Summarization Evaluation}

\author{Boxuan Lyu \zhname{吕博轩}$^{\text{1,2}}$, Soichiro Murakami$^{\text{2}}$, Hidetaka Kamigaito$^{\text{2,3}}$, and Peinan Zhang$^{\text{2}}$ \\
  $^{\text{1}}$Institute of Science Tokyo, $^{\text{2}}$CyberAgent, \\$^{\text{3}}$Nara Institute of Science and Technology\\
  \texttt{\url{lyu@lr.first.iir.isct.ac.jp}}\\ \texttt{\url{{murakami_soichiro,zhang_peinan}@cyberagent.co.jp}}\\ \texttt{\url{kamigaito.h@is.naist.jp}}}

\begin{document}
\maketitle
\begin{abstract}
Automatic summarization metrics typically return a single holistic score, which reveals little about where errors occur, what type they are, and how severe they are.
We introduce \textsc{AutoSumMQM}, an LLM-based metric that adapts the Multidimensional Quality Metrics (MQM) framework to summarization: given a source document and a summary, it identifies error spans and assigns each of them attributes such as type and severity.
These annotations are then aggregated into faithfulness and overall quality scores.
We further apply Minimum Bayes Risk (MBR) decoding to \textsc{AutoSumMQM} at inference time and propose MBR distillation, a fully unsupervised training method based on it.
To meta-evaluate span-level outputs, we propose Span Error-Mass Agreement (SEMA), which measures agreement between predicted and human error annotations in span location, type, subtype, and severity.
Across four benchmarks and two open-weight LLMs, \textsc{AutoSumMQM} is competitive with state-of-the-art metrics on faithfulness and overall quality while also providing span-level error feedback.
MBR decoding and distillation further improve overall quality evaluation and span-level agreement.
The code and models will be made publicly available once the paper is accepted.
\end{abstract}

\begin{figure}[!t]
  \centering
  \includegraphics[width=\columnwidth]{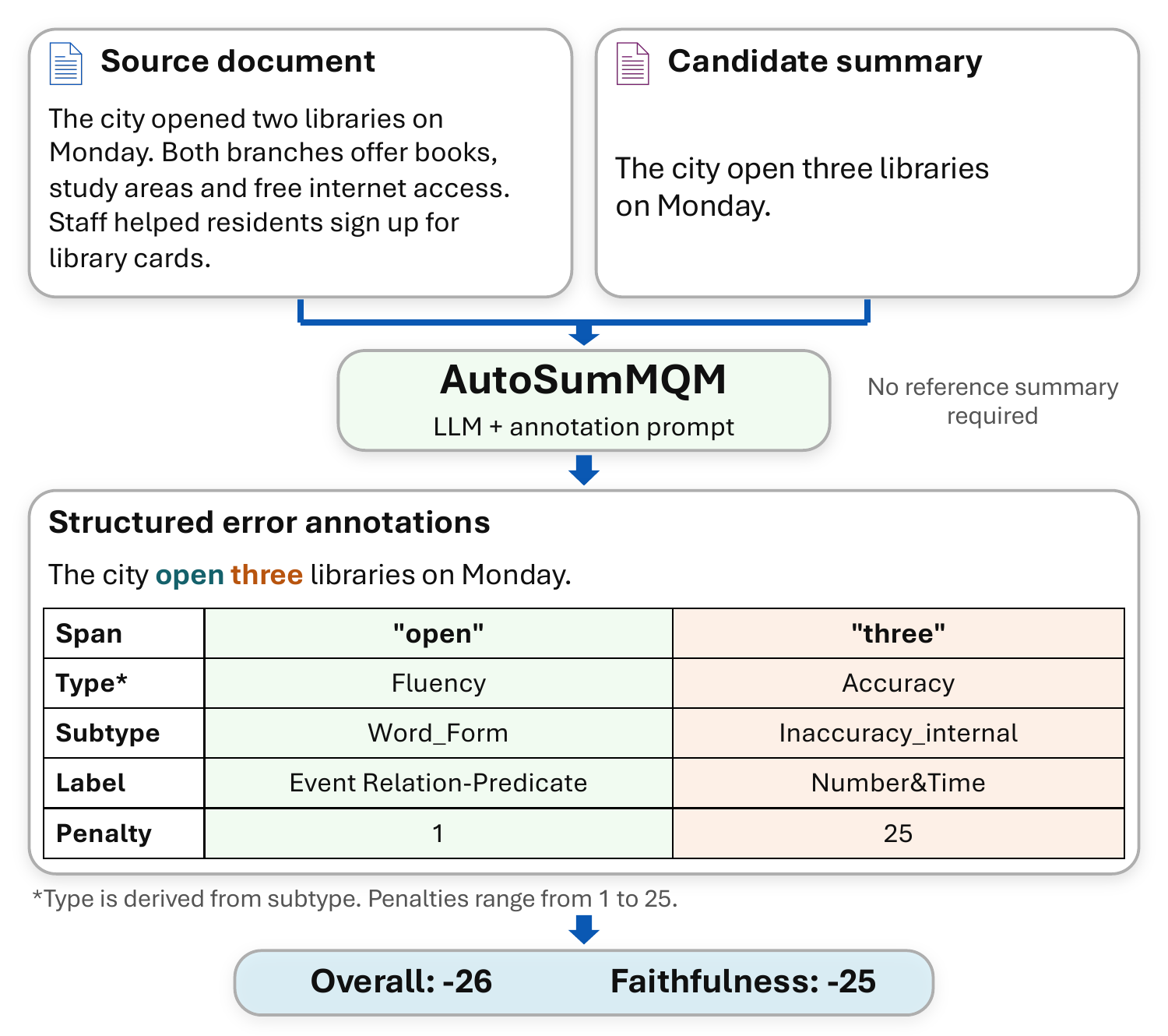}
  \caption{Overview of \textsc{AutoSumMQM}. Given a source document and a summary, an LLM outputs structured error annotations (JSON format): a list of errors, each with a span, a subtype (which determines the type), a label for the affected content, and a severity penalty from 1 (minor) to 25 (critical). The overall score negates the sum of all penalties ($-(1+25)=-26$); the faithfulness score counts only faithfulness subtypes, excluding the Fluency error ($-25$).}
  \label{fig:autosummqm_io}
\end{figure}

\section{Introduction}
Recent automatic summarization metrics correlate well with human judgments at the summary and system levels \cite{fizz,fenice,unieval,seahorse,menli}, making them useful for model development and benchmarking.
However, most of them reduce summary quality to a single score, which can show that one summary is better than another but not \emph{where} an error occurs, \emph{what type} of error it is, or \emph{how severe} it is.
Fine-grained human evaluation protocols provide this information by marking error spans and assigning each of them attributes such as category and severity \cite{mt_mqm,polytope}.
Our goal is an automatic metric that provides the same kind of diagnosis.

Building such a metric raises difficulties at three stages.
\emph{Inference} requires locating error spans and assigning several attributes to each of them, which is much harder than predicting a single score.
\emph{Training} is limited by data, as no dataset with multidimensional span-level human annotations is large enough to train on.
\emph{Meta-evaluation} needs new measures: summary- and system-level correlations do not reflect span-level agreement, and existing span-level measures \cite{wmtqe23,softf1} do not check whether error attributes match.

In this work, we address all three stages.
For inference, we propose \textbf{\textsc{AutoSumMQM}}, an LLM-based metric that adapts the Multidimensional Quality Metrics (MQM) framework \cite{mt_mqm,polytope} to summarization, following AutoMQM \cite{automqm} in machine translation (Figure~\ref{fig:autosummqm_io}).
Given only a source document and a summary, without a reference summary, it predicts a set of errors, each consisting of a span, a subtype (which determines the type), a label for the affected content, and a severity penalty.
The penalties are aggregated into faithfulness and overall quality scores, so \textsc{AutoSumMQM} can serve as a conventional scalar metric while also giving feedback on individual errors.

To spend additional computation at inference time, LLM-based evaluators often average several sampled scores \cite{tts}; however, since \textsc{AutoSumMQM} produces an error set instead of a scalar score, simple averaging cannot be applied.
We therefore apply \textbf{Minimum Bayes Risk (MBR) decoding} \cite{speech_mbr1,speech_mbr2,smt_mbr1}, which samples multiple candidate annotations and selects the one with the highest expected utility against the others; its utility combines span-level and summary-level agreement.

For training, we propose \textbf{MBR distillation}, a fully unsupervised method adapted from machine translation \cite{mbr_distill1,mbr_distill2,mbr_distill3}: it runs MBR decoding on unlabeled document--summary pairs and uses the candidates with the highest and lowest MBR scores as preference pairs for Direct Preference Optimization (DPO) \cite{dpo}.
The distilled model uses only greedy decoding yet often matches or exceeds MBR decoding.

For meta-evaluation, we propose \textbf{Span Error-Mass Agreement (SEMA)}, which compares predicted and human annotations character by character, weighting each character by the severity of the error that covers it, at four granularity levels: span location, type, subtype, and severity.

Across four benchmarks and two LLMs, \textsc{AutoSumMQM} is competitive with state-of-the-art metrics in faithfulness and overall quality evaluation, and at the span level its agreement with human annotations is significantly higher than that of empty and random baselines.
MBR decoding generally improves overall quality evaluation and span-level agreement, and MBR distillation brings further gains in many settings.

In summary, our contributions are
(1) \textsc{AutoSumMQM}, a reference-free metric whose multidimensional span-level error annotations can also be aggregated into conventional scores;
(2) MBR decoding for \textsc{AutoSumMQM}, and MBR distillation, which transfers its gains to greedy decoding without human annotations; and
(3) SEMA, a span-level meta-evaluation metric that measures agreement in location, type, subtype, and severity.


\section{Related Work}
\label{sec:related_work}

Automatic summarization metrics have progressed from surface-overlap metrics such as ROUGE \cite{rouge} to learned metrics such as BERTScore \cite{bertscore}, with much higher correlation with human judgments.
Faithfulness has received particular attention, and state-of-the-art faithfulness metrics include FIZZ \cite{fizz} and FENICE \cite{fenice}.

However, both metric development and meta-evaluation mostly focus on the summary or system level.
Span-level studies mainly target a single error type, such as hallucination, with dedicated benchmarks such as RAGTruth \cite{ragtruth} and FaithBench \cite{faithbench}.
Multidimensional span-level evaluation remains rare, likely because the MQM-style protocol \cite{mt_mqm}, which is standard in machine translation and has been automated there with LLMs \cite{automqm}, has received little attention in summarization; PolyTope \cite{polytope} is still the only summarization benchmark with such annotations.
To our knowledge, this work is the first to explore multidimensional span-level metrics for summarization by using LLMs to imitate MQM-style annotation.


\section{Multidimensional Span-Level Summarization Evaluation}
\label{sec:mqm}

\subsection{Task Definition}
\label{sec:task_defineition}

We follow the annotation protocol of PolyTope \cite{polytope}, a human evaluation dataset for summarization built on the MQM framework \cite{mt_mqm}.
Under this protocol, an evaluator (a human annotator or an automatic metric) reads a source document and a candidate summary and marks every error in the summary.
For each error, the evaluator specifies its \emph{location} (the offending span), its \emph{type} and \emph{subtype} (what kind of error it is, e.g., an Accuracy error of the subtype Omission), its \emph{label} (which part of the content it affects, e.g., Number\&Time), and its \emph{severity} (e.g., Critical).
Table~\ref{tab:taxonomy} lists the possible values.
The type is determined by the subtype, and the severity is determined by the subtype--label pair through a fixed severity matrix; an annotator therefore decides only the span, the subtype, and the label.

Formally, let $x=(d,y)$ be an input consisting of a source document $d$ and a summary $y=y_1\cdots y_n$ of $n$ characters.
An \emph{error annotation} of $x$ is a finite set $E=\{e_1,\dots,e_{|E|}\}$ of errors.
Each error is a tuple $e=(t_e, c_e, \ell_e, \sigma_e)$, where $t_e$ is the span text quoted verbatim from $y$, $c_e\in\mathcal{C}$ is the subtype, $\ell_e\in\mathcal{L}$ is the label, and $\sigma_e\in\mathcal{S}=\{\text{minor},\text{major},\text{critical}\}$ is the severity.
\footnote{Omission is the only exception to spans quoted from $y$: our evaluator quotes the missing content from $d$, whereas PolyTope's human Omission spans mostly quote the CNN/DM reference highlights (Appendix~\ref{sec:app_omission}).}
The type of $e$ is $\tau(c_e)$ for a fixed map $\tau:\mathcal{C}\to\mathcal{T}$, and the severity matrix is a partial map $\sigma:\mathcal{C}\times\mathcal{L}\to\mathcal{S}$ with $\sigma_e=\sigma(c_e,\ell_e)$, defined only on the admissible subtype--label combinations.
Let $\mathcal{H}$ denote the space of admissible annotations.
An evaluator is a function $f:x\mapsto E\in\mathcal{H}$.
We write $G$ for the human annotation of $x$ and $H$ for the annotation predicted by an automatic metric.
\begin{table}[t]
\centering
\small
\begin{tabular}{@{}l>{\raggedright\arraybackslash}p{0.80\columnwidth}@{}}
\toprule
\textbf{Level} & \textbf{Values} \\
\midrule
Type & Accuracy, Fluency, Coherence$^\dagger$ \\
\addlinespace[2pt]
Subtype & \emph{Accuracy:} Omission, Addition, Inaccuracy\_internal, Inaccuracy\_external, Positive\_Negative\_Aspect\newline
\emph{Fluency:} Duplication, Word\_Order, Word\_Form, Unintelligible$^\dagger$\newline
\emph{Coherence:} Incoherence$^\dagger$, Dangling\_Reference$^\dagger$ \\
\addlinespace[2pt]
Label & Event Entity-Subject, Event Entity-Object, Event Relation-Predicate, Number\&Time, Place\&Name, Attribute, Grammar Function Words, Whole Sentence \\
\addlinespace[2pt]
Severity & Minor, Major, Critical \\
\bottomrule
\end{tabular}
\caption{Values available at each level of the PolyTope annotation protocol \cite{polytope}. Each subtype and label is defined in the prompt (Appendix~\ref{sec:app_prompt}). $^\dagger$: extensions introduced in this work (\S\ref{sec:autosumqm}).}
\label{tab:taxonomy}
\end{table}

\subsection{\textsc{AutoSumMQM}}
\label{sec:autosumqm}

\textsc{AutoSumMQM} produces such annotations by prompting an instruction-following LLM to locate all errors in the summary and assign their attributes in a single generation (Figure~\ref{fig:autosummqm_io}).
Formally, \textsc{AutoSumMQM} instantiates the evaluator $f$ of \S\ref{sec:task_defineition} with an LLM $M$ and a prompt template $\mathcal{P}$:
\begin{equation}
H=M(\mathcal{P}(d,y)),
\label{eq:autosummqm}
\end{equation}
where $M(\cdot)$ denotes decoding from the LLM.
Each predicted error consists of a subtype $c_e$, a label $\ell_e$, a verbatim span $t_e$, and a numeric severity penalty $\rho_e\in[1,25]$.
The penalty is anchored at 1, 5, and 25 for minor, major, and critical errors, respectively, following the penalty scale of PolyTope.\footnote{The categorical severity $\sigma_e$ used for meta-evaluation is derived from $(c_e,\ell_e)$ through the severity matrix, exactly as for human annotations (\S\ref{sec:meta_eval}).}
We let the LLM predict the penalties instead of deriving them from the severity matrix because this generally yields better summary-level agreement with human judgments (Appendix~\ref{sec:app_sev}).
The prompt (Appendix~\ref{sec:app_prompt}) defines the subtypes and labels, gives the annotation guidelines and the output format, and includes five in-context examples.

\paragraph{Extended Taxonomy}
The original PolyTope taxonomy does not fully cover the quality dimensions of other benchmarks, such as coherence and fluency in SummEval \cite{summeval}.
We therefore add three subtypes for such errors: Incoherence and Dangling\_Reference under a new Coherence type, and Unintelligible under Fluency (marked with $^\dagger$ in Table~\ref{tab:taxonomy}).
These subtypes contribute only to the summary-level scores on benchmarks other than PolyTope; on PolyTope, whose human annotations use the original taxonomy, we map them to Addition (\S\ref{sec:exp_setup}).

\paragraph{Scores}
The overall quality score of a summary is the negated sum of its penalties, and the faithfulness score restricts the sum to the subtypes $\mathcal{C}_{\text{faith}}\subset\mathcal{C}$ that concern faithfulness (\S\ref{sec:exp_setup}):
\begin{align}
\mathrm{score}(H)&=-\sum_{e\in H}\rho_e,\label{eq:score_all}\\
\mathrm{score}_{\text{faith}}(H)&=-\sum_{e\in H:\,c_e\in\mathcal{C}_{\text{faith}}}\rho_e.\label{eq:score_faith}
\end{align} 
A system-level score is the mean of the summary-level scores of a system's summaries.

\subsection{Span-Level Meta-Evaluation}
\label{sec:meta_eval}

Existing span-level meta-evaluation metrics \cite{wmtqe23,softf1} measure how well predicted error spans overlap human-annotated ones but ignore whether their \emph{attributes} match; SEMA also compares the attributes.

SEMA compares the human annotation $G$ and the predicted annotation $H$ of the same summary character by character.
Every character covered by an error carries an \emph{error mass} that grows with the severity of the error, and SEMA is the F-score between the masses that the two annotations place on the summary.
What counts as agreement depends on a granularity level $\lambda$: at the coarsest level, a character contributes agreement mass whenever both annotations mark it as erroneous; at finer levels, the errors covering it must also share the type, then the subtype, and finally the severity.
The drop between adjacent levels therefore shows in which attribute the metric fails.

Formally, let $[n]=\{1,\dots,n\}$ be the character positions of $y$.
We exclude Omission errors, whose spans do not quote $y$ (\S\ref{sec:task_defineition}), as well as errors whose spans do not occur verbatim in $y$.
For each remaining error $e$, let $b_e$ be the start position of the first occurrence of its span in $y$;\footnote{Only 1.71\% and 2.45\% of the spans predicted by \code{Gemma-4-31B-it} and \code{Qwen3.5-27B}, respectively, occur more than once in the summary, so this simple rule suffices.} the extent of $e$ is the set of character positions $I(e)=[b_e,\,b_e+|t_e|)\cap[n]$.
Each such error also receives the weight $w_e=w(\sigma_e)$ of its severity, where $w:\mathcal{S}\to\mathbb{R}_{>0}$ is non-decreasing in severity and $\sigma_e=\sigma(c_e,\ell_e)$ is derived through the severity matrix for both $G$ and $H$.
The \emph{mass profile} of an annotation $E$ is
$m_E(p)=\max\{w_e : e\in E,\ p\in I(e)\}$,
with $m_E(p)=0$ when no error covers $p$, and its \emph{total mass} is $\lVert E\rVert=\sum_{p\in[n]} m_E(p)$; overlapping and nested spans are thus counted only once.
The granularity level $\lambda\in\{\text{loc},\text{type},\text{subtype},\text{severity}\}$ fixes the key that two errors must share for their overlap to count:
\begin{equation}
\kappa_\lambda(e)=
\begin{cases}
()& \lambda=\text{loc},\\
(\tau(c_e))& \lambda=\text{type},\\
(c_e)& \lambda=\text{subtype},\\
(c_e,\sigma_e)& \lambda=\text{severity}.
\end{cases}\nonumber
\end{equation}
Let $C^\lambda_E(p)=\{(\kappa_\lambda(e),w_e): e\in E,\ p\in I(e)\}$ be the cover set of $E$ at position $p$.
The agreement mass of $H$ and $G$ at level $\lambda$ sums, over positions, the mass of the lighter error in the heaviest key-matched pair of errors covering the position:
\begin{align}
a_\lambda(p)&=\max\bigl\{\min(w,w'):(\kappa,w)\in C^\lambda_H(p),\nonumber\\
&\qquad(\kappa',w')\in C^\lambda_G(p),\ \kappa=\kappa'\bigr\},\nonumber\\
A_\lambda(H,G)&=\sum_{p\in[n]} a_\lambda(p),
\label{eq:agreement}
\end{align}
with $\max\emptyset=0$, so that a position contributes nothing when no keys match.
Finally, with a smoothing constant $\varepsilon>0$ and abbreviating $A_\lambda=A_\lambda(H,G)$, we define the precision, recall, and SEMA at level $\lambda$ as
\begin{align}
P_\lambda&=\frac{A_\lambda+\varepsilon}{\lVert H\rVert+\varepsilon},\qquad
R_\lambda=\frac{A_\lambda+\varepsilon}{\lVert G\rVert+\varepsilon},\nonumber\\
\mathrm{SEMA}_\lambda&=\frac{2P_\lambda R_\lambda}{P_\lambda+R_\lambda}
=\frac{2(A_\lambda+\varepsilon)}{\lVert H\rVert+\lVert G\rVert+2\varepsilon}.
\label{eq:sema}
\end{align}
Since $A_\lambda\le\min(\lVert H\rVert,\lVert G\rVert)$, we have $P_\lambda,R_\lambda\in(0,1]$ and $\mathrm{SEMA}_\lambda\in(0,1]$.
The corpus-level SEMA averages $\mathrm{SEMA}_\lambda(H,G)$ over summaries.

Because $\mathrm{SEMA}_\lambda$ is symmetric in $H$ and $G$, it can also serve as a utility function between two candidate annotations in MBR decoding (\S\ref{sec:mbr}).
Appendix~\ref{sec:app_sema} lists further properties of SEMA and compares it with SoftF1 \cite{softf1}.


\section{MBR for \textsc{AutoSumMQM}}
\label{sec:mbr}

\subsection{MBR Decoding}
\label{sec:mbr_decoding}
\begin{figure}[t]
  \centering
  \includegraphics[width=\columnwidth]{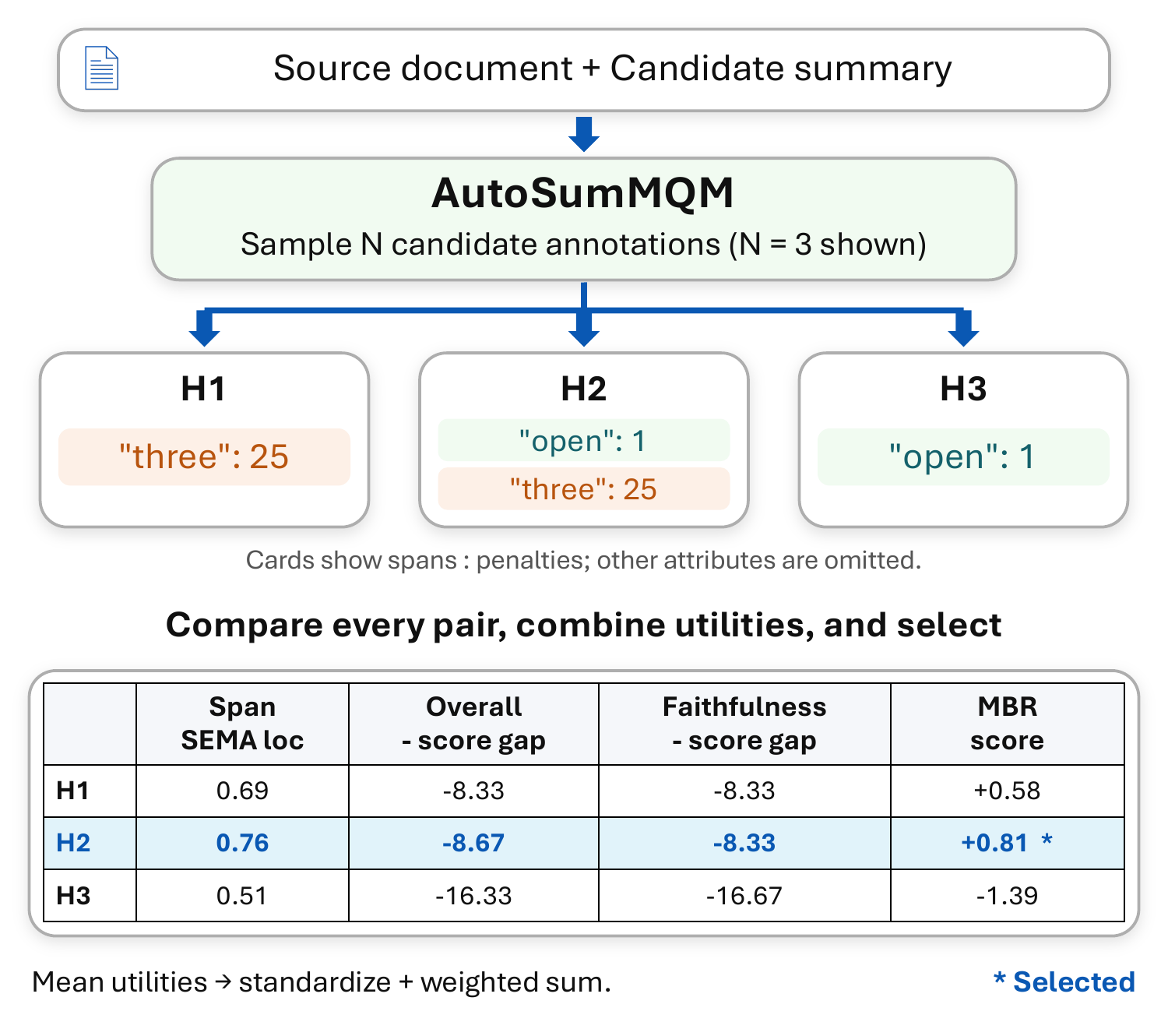}
  \caption{MBR decoding with three candidate annotations for the example
  in Figure~\ref{fig:autosummqm_io}. Mean pairwise utilities are standardized
  and combined with weights $(0.375, 0.375, 0.25)$. The candidate with the
  highest MBR score ($H_2$, marked with an asterisk) is selected.}
  \label{fig:mbr_decoding}
\end{figure}
Because sampled outputs of \textsc{AutoSumMQM} are sets of errors, they cannot be aggregated by their mode or mean, as is common for LLM-based evaluators \cite{tts}.
We instead use MBR decoding, a reranking method widely used in speech recognition \cite{speech_mbr1,speech_mbr2} and statistical machine translation (MT) \cite{smt_mbr1,smt_mbr2}: it draws several candidates from the model and selects the one with the lowest expected risk, or equivalently the highest expected utility, against the other candidates (Figure~\ref{fig:mbr_decoding}).

Formally, for an input $x=(d,y)$, we sample $N$ candidate annotations $\mathcal{H}_N=\{H_1,\dots,H_N\}$ from $M(\cdot\mid\mathcal{P}(d,y))$.
The MBR score of a candidate is its expected utility with respect to the unknown human annotation $G$, which we approximate with the candidates themselves as support hypotheses under a uniform distribution:
\begin{align}
\mathrm{score}^{\mathrm{MBR}}(H_i)&=\mathbb{E}_{G}\bigl[u(H_i,G)\mid x\bigr]\nonumber\\
&\approx\frac{1}{N}\sum_{j=1}^{N}u(H_i,H_j),
\label{eq:mbr}
\end{align}
where $u(\cdot,\cdot)$ is a utility function between two annotations.
MBR decoding outputs $H^{\mathrm{MBR}}=\arg\max_{H_i\in\mathcal{H}_N}\mathrm{score}^{\mathrm{MBR}}(H_i)$.

\paragraph{Utility}
Because \textsc{AutoSumMQM} is evaluated at both the span and summary levels, we combine three utilities:
\begin{align}
u_1(H_i,H_j)&=\mathrm{SEMA}_{\text{loc}}(H_i,H_j),\nonumber\\
u_2(H_i,H_j)&=-\lvert\mathrm{score}(H_i)-\mathrm{score}(H_j)\rvert,\nonumber\\
u_3(H_i,H_j)&=-\lvert\mathrm{score}_{\text{faith}}(H_i)-\mathrm{score}_{\text{faith}}(H_j)\rvert. \nonumber
\label{eq:utilities}
\end{align}
$u_1$ measures span-level agreement with SEMA at the location level (\S\ref{sec:meta_eval}), and $u_2$ and $u_3$ measure summary-level agreement in the overall quality and faithfulness scores (Eqs.~\ref{eq:score_all}--\ref{eq:score_faith}).
Since the three utilities have different scales, we compute the expected utility of Eq.~\eqref{eq:mbr} for each of them, standardize it across the $N$ candidates, and take a weighted sum as the final MBR score:
\begin{equation}
\mathrm{score}^{\mathrm{MBR}}(H_i)=\sum_{k=1}^{3}\alpha_k\,\frac{\bar u_k(H_i)-\mu_k}{s_k},
\label{eq:mbr_combined}
\end{equation}
where $\bar u_k(H_i)=\frac{1}{N}\sum_{j}u_k(H_i,H_j)$, $\mu_k$ and $s_k$ are the mean and standard deviation of $\bar u_k$ over the $N$ candidates, and the weights $\alpha_k$ are given in \S\ref{sec:exp_setup}.

\subsection{MBR Distillation}
\label{sec:mbr_distill}

MBR decoding is expensive because it samples $N$ candidates and compares every pair of them.
Following prior work in MT \cite{mbr_distill1,mbr_distill2,mbr_distill3}, MBR distillation trains the model on annotations selected by MBR decoding, so that it retains the benefits of MBR decoding with greedy decoding at inference time.
Since no dataset for this task provides enough human annotations for training, these annotations serve as pseudo-labels for fully unsupervised training with DPO \cite{dpo}.

Formally, let $M_\theta$ be the LLM with parameters $\theta$, initialized from the base model $M$ in Eq.~\eqref{eq:autosummqm}.
For each unlabeled input $x_i$, we run MBR decoding and take the candidate with the highest MBR score as the preferred annotation $H_i^{+}$ and the one with the lowest score as the rejected annotation $H_i^{-}$.
We then update $\theta$ with the DPO loss:
\begin{align}
\mathcal{L}(\theta)&=-\sum_{i}\log\,\mathrm{sigmoid}(\beta\,\Delta_i),\nonumber\\
\Delta_i&=\log\frac{M_\theta(H_i^{+}\mid x_i)}{M_\theta(H_i^{-}\mid x_i)}-\log\frac{M(H_i^{+}\mid x_i)}{M(H_i^{-}\mid x_i)},\nonumber
\label{eq:dpo}
\end{align}
where $M$ serves as the frozen reference model, $\beta$ is the regularization parameter, and $M_\theta(H\mid x_i)$ abbreviates $M_\theta(H\mid\mathcal{P}(x_i))$.


\section{Experiments}
\label{sec:exp}

\subsection{Experimental Setup}
\label{sec:exp_setup}

\begin{table*}[t]
\centering
\small
\setlength{\tabcolsep}{4.5pt}
\begin{tabular}{@{}lccccccccc@{}}
\toprule
& \multicolumn{3}{c}{AggreFact} & \multicolumn{3}{c}{SummEval (consistency)} & \multicolumn{3}{c}{SEAHORSE (attribution)} \\
\cmidrule(lr){2-4}\cmidrule(lr){5-7}\cmidrule(lr){8-10}
\textbf{Metric} & BalAcc & Acc$^{*}_{\mathrm{eq}}$ & SPA & $\rho$ & Acc$^{*}_{\mathrm{eq}}$ & SPA & $\rho$ & Acc$^{*}_{\mathrm{eq}}$ & SPA \\
\midrule
\multicolumn{10}{@{}l}{\emph{Non-LLM metrics}} \\
ROUGE \cite{rouge} & .706 & .777 & .810 & .140 & .672 & .586 & .139 & .525 & .755 \\
BERTScore \cite{bertscore} & .756 & .783 & .645 & .167 & .672 & .467 & .176 & .527 & .734 \\
MoverScore \cite{moverscore} & .687 & .777 & .740 & .125 & .673 & .526 & .170 & .526 & .727 \\
MENLI \cite{menli} & .728 & .777 & .766 & .170 & .673 & .827 & .230 & .526 & .758 \\
SummaC-Conv \cite{summac} & .784 & .780 & .700 & .411 & .697 & .794 & .154 & .526 & .498 \\
FENICE \cite{fenice} & .832 & .780 & .739 & .417 & .763 & .897 & .372 & .537 & .790 \\
FIZZ \cite{fizz} & .783 & .780 & .800 & .307 & .698 & .767 & .231 & .537 & .517 \\
UniEval \cite{unieval} & .786 & .781 & .663 & .439 & .751 & .789 & .336 & .543 & .809 \\
\midrule
\multicolumn{10}{@{}l}{\emph{Fine-tuned LLM metric}} \\
TIGERScore-13B \cite{tigerscore} & .766 & .789 & .676 & .433 & .754 & .869 & .323 & .534 & .782 \\
\midrule
\multicolumn{10}{@{}l}{\emph{LLM-based metrics} (\code{Gemma-4-31B-it})} \\
ZS \cite{chatgpt_eval} & \underline{\textbf{.866}} & \underline{\textbf{.819}} & .714 & .650 & .798 & .894 & .443 & \underline{\textbf{.588}} & .786 \\
Rating \cite{chatgpt_eval} & .836 & .780 & .703 & \underline{.665} & \underline{.816} & \underline{\textbf{.917}} & .438 & .556 & .786 \\
G-Eval \cite{geval} & .837 & .786 & .700 & \underline{.664} & \underline{.814} & \underline{.916} & .418 & .568 & .785 \\
FineSurE \cite{finesure} & .838 & .782 & \underline{\textbf{.927}} & .634 & .766 & .891 & .412 & .575 & .764 \\
\rowcolor{autosummqmshade}
\textsc{AutoSumMQM} & \underline{.860} & .778 & .679 & .621 & \underline{.818} & \underline{.914} & \underline{\textbf{.475}} & .553 & .756 \\
\rowcolor{autosummqmshade}
\quad + MBR decoding & \underline{.863} & .781 & .679 & .627 & \underline{.822} & \underline{.915} & \underline{\textbf{.475}} & .565 & .758 \\
\rowcolor{autosummqmshade}
\quad + MBR distillation & \underline{.860} & .778 & .679 & .642 & \underline{\textbf{.824}} & \underline{.910} & \underline{\textbf{.475}} & .558 & .753 \\
\midrule
\multicolumn{10}{@{}l}{\emph{LLM-based metrics} (\code{Qwen3.5-27B})} \\
ZS \cite{chatgpt_eval} & \underline{.863} & .811 & .725 & \underline{.676} & .809 & .907 & .424 & .576 & \underline{.814} \\
Rating \cite{chatgpt_eval} & .741 & .777 & .750 & .571 & .779 & .875 & .317 & .525 & \underline{\textbf{.817}} \\
G-Eval \cite{geval} & .848 & .786 & .696 & \underline{\textbf{.691}} & \underline{.820} & \underline{.914} & .421 & .564 & .800 \\
FineSurE \cite{finesure} & .803 & .777 & .854 & .560 & .739 & .878 & .345 & .559 & .764 \\
\rowcolor{autosummqmshade}
\textsc{AutoSumMQM} & .848 & .780 & .677 & .603 & .810 & \underline{\textbf{.917}} & .413 & .539 & .778 \\
\rowcolor{autosummqmshade}
\quad + MBR decoding & .851 & .779 & .682 & .550 & .811 & \underline{.910}& .426 & .549 & .766 \\
\rowcolor{autosummqmshade}
\quad + MBR distillation & .855 & .778 & .699 & .642 & .809 & .901 & .419 & .543 & .745 \\
\bottomrule
\end{tabular}
\caption{Faithfulness evaluation. The binary AggreFact is evaluated with balanced accuracy (BalAcc), and SummEval (consistency) and SEAHORSE (attribution) with summary-level Spearman correlation ($\rho$); Acc$^{*}_{\mathrm{eq}}$ and SPA are summary- and system-level pairwise accuracies (\S\ref{sec:exp_setup}). Bold: best per column; underlined: in the top-performing significance cluster of the column (Perm-Both test \cite{pb_test}, $p<0.05$).}
\label{tab:faith}
\end{table*}
\paragraph{Meta-Evaluation}
We meta-evaluate metrics on faithfulness and overall quality at the summary and system levels.
For faithfulness, we use AggreFact \cite{aggrefact}, the consistency dimension of SummEval \cite{summeval}, and the attribution dimension of SEAHORSE \cite{seahorse}; for overall quality, we use the aggregated overall judgments of SummEval and SEAHORSE and the MQM scores of PolyTope.
PolyTope is the only public benchmark with multidimensional span-level annotations, so we also use it for span-level meta-evaluation.
\textsc{AutoSumMQM} is scored with $\mathrm{score}_{\text{faith}}$ on the faithfulness benchmarks and with $\mathrm{score}$ on the overall quality benchmarks.
The meta-evaluation metrics are Acc$^{*}_{\mathrm{eq}}$ \cite{acc_eq} at the summary level, SPA \cite{spa} at the system level, and SEMA at the span level.
At the summary level, we also report Spearman's $\rho$; for AggreFact, whose human labels are binary, we instead report balanced accuracy (BalAcc), as recommended by \citet{aggrefact}.
At the summary and system levels, we compare all pairs of metrics with the Perm-Both hypothesis test \cite{pb_test} ($p<0.05$) and group them into significance clusters as in the WMT Metrics shared task \cite{wmt23_metrics} (Appendix~\ref{sec:app_bench}).
For SEMA, we set $w(\text{critical})=2$, $w(\text{major})=1$, $w(\text{minor})=0.5$, and $\varepsilon=1$.
Appendix~\ref{sec:app_bench} details the benchmarks and the meta-evaluation protocols.

\paragraph{Baselines}
We compare \textsc{AutoSumMQM} with eight non-LLM metrics, the fine-tuned LLM metric TIGERScore-13B \cite{tigerscore}, and four LLM-based metrics that use the same base LLMs as \textsc{AutoSumMQM}: ZS and Rating \cite{chatgpt_eval}, G-Eval \cite{geval}, and FineSurE \cite{finesure}.
Appendix~\ref{sec:app_baselines} gives their details.

\paragraph{Models for \textsc{AutoSumMQM}}
We use two base LLMs, \code{Gemma-4-31B-it} and \code{Qwen3.5-27B}.
The five in-context examples come from five PolyTope documents held out from all evaluations.
For PolyTope, we map the three extended subtypes to Addition before computing summary-level scores or SEMA.
The faithfulness score sums over $\mathcal{C}_{\text{faith}}=\{$Inaccuracy\_internal, Inaccuracy\_external, Positive\_Negative\_Aspect$\}$.
Apart from MBR decoding, we always use greedy decoding.\footnote{We run inference with vLLM and enforce the output format with its structured outputs.}

\paragraph{MBR Setup}
For both MBR decoding and MBR distillation, we draw $N=64$ independent samples per input without deduplication, with temperatures of $3.2$ for \code{Gemma-4-31B-it} and $1.5$ for \code{Qwen3.5-27B} and with the top-$k$ and top-$p$ values recommended for each model.
The utility weights in Eq.~\eqref{eq:mbr_combined} are $\alpha_1=\alpha_2=0.375$ and $\alpha_3=0.25$.
We chose these settings by manually inspecting the outputs for a few examples rather than by a large-scale hyperparameter search.\footnote{Such a search could overfit the few available benchmarks and would be costly: MBR decoding takes roughly $N$ times as long as greedy decoding, and one MBR distillation run takes about 30 NVIDIA A100 GPU hours.}
Appendix~\ref{sec:app_mbr_distill} gives the details of MBR distillation.

\subsection{Experimental Results}\label{sec:results}

Tables~\ref{tab:faith}--\ref{tab:span} show the results.

\paragraph{\textsc{AutoSumMQM}}
On the overall quality benchmarks, \textsc{AutoSumMQM} generally outperforms ZS, Rating, and FineSurE in summary- and system-level pairwise accuracy.
G-Eval, whose prompts were developed on SummEval (Appendix~\ref{sec:app_baselines}), is stronger at the summary level on SummEval and SEAHORSE, but \textsc{AutoSumMQM} is better at the system level in most settings and, with MBR distillation, on all PolyTope metrics.
On the faithfulness benchmarks, the comparison with the LLM-based metrics is mixed, and \textsc{AutoSumMQM} is competitive with the state-of-the-art non-LLM metrics.
At the span level, its agreement with human annotations is significantly higher than that of the Empty and Random baselines (paired bootstrap test \cite{pbs}, 10,000 resamples, $p\le 0.05$).
Since PolyTope's multi-annotator subset \cite{polytope} is not public, we cannot compare this agreement with inter-annotator agreement, which we leave to future work.

\paragraph{MBR Decoding and Distillation}
MBR decoding generally improves overall quality and span-level evaluation.
MBR distillation yields further gains in many settings while using only greedy decoding at inference time.
Their gains in faithfulness evaluation are small or inconsistent (\S\ref{sec:ana_faith}).

\begin{table*}[t]
\centering
\small
\setlength{\tabcolsep}{4.5pt}
\begin{tabular}{@{}lccccccccc@{}}
\toprule
& \multicolumn{3}{c}{SummEval (overall)} & \multicolumn{3}{c}{SEAHORSE (overall)} & \multicolumn{3}{c}{PolyTope} \\
\cmidrule(lr){2-4}\cmidrule(lr){5-7}\cmidrule(lr){8-10}
\textbf{Metric} & $\rho$ & Acc$^{*}_{\mathrm{eq}}$ & SPA & $\rho$ & Acc$^{*}_{\mathrm{eq}}$ & SPA & $\rho$ & Acc$^{*}_{\mathrm{eq}}$ & SPA \\
\midrule
\multicolumn{10}{@{}l}{\emph{Non-LLM metrics}} \\
ROUGE \cite{rouge} & .219 & .541 & .683 & .268 & .456 & .827 & .462 & .553 & .760 \\
BERTScore \cite{bertscore} & .420 & .613 & .699 & .420 & .504 & .814 & .384 & .564 & .805 \\
MoverScore \cite{moverscore} & .228 & .546 & .612 & .332 & .472 & .832 & .470 & .580 & .821 \\
MENLI \cite{menli} & .217 & .547 & .791 & .266 & .458 & .801 & .161 & .464 & .761 \\
SummaC-Conv \cite{summac} & .244 & .553 & .666 & .018 & .381 & .411 & .238 & .511 & .683 \\
FENICE \cite{fenice} & .288 & .601 & .778 & .327 & .481 & .761 & .350 & .549 & .755 \\
FIZZ \cite{fizz} & .231 & .529 & .652 & .116 & .408 & .431 & .206 & .511 & .725 \\
UniEval \cite{unieval} & .638 & \underline{\textbf{.713}} & .861 & .517 & .556 & \underline{\textbf{.914}} & .418 & .592 & .776 \\
\midrule
\multicolumn{10}{@{}l}{\emph{Fine-tuned LLM metric}} \\
TIGERScore-13B \cite{tigerscore} & .536 & .494 & .887 & .442 & .511 & .867 & .344 & .458 & .931 \\
\midrule
\multicolumn{10}{@{}l}{\emph{LLM-based metrics} (\code{Gemma-4-31B-it})} \\
ZS \cite{chatgpt_eval} & .467 & .292 & .792 & .418 & .444 & .818 & .369 & .360 & .789 \\
Rating \cite{chatgpt_eval} & .479 & .287 & .823 & .474 & .504 & .844 & .361 & .359 & .811 \\
G-Eval \cite{geval} & .701 & .681 & .876 & .577 & \underline{\textbf{.573}} & .871 & .494 & .605 & .800 \\
FineSurE \cite{finesure} & .440 & .595 & .849 & .429 & .510 & .863 & --- & --- & --- \\
\rowcolor{autosummqmshade}
\textsc{AutoSumMQM} & .494 & .611 & .895 & .469 & .544 & .876 & .471 & .581 & .929 \\
\rowcolor{autosummqmshade}
\quad + MBR decoding & .540 & .652 & \underline{.905} & .536 & \underline{.559} & .865 & \underline{.552} & \underline{.617} & \underline{\textbf{.976}} \\
\rowcolor{autosummqmshade}
\quad + MBR distillation & .594 & .651 & \underline{\textbf{.924}} & .551 & \underline{.559} & .870 & .523 & \underline{.613} & \underline{.966} \\
\midrule
\multicolumn{10}{@{}l}{\emph{LLM-based metrics} (\code{Qwen3.5-27B})} \\
ZS \cite{chatgpt_eval} & .469 & .281 & .792 & .439 & .467 & .840 & .379 & .359 & .821 \\
Rating \cite{chatgpt_eval} & .398 & .248 & .747 & .390 & .407 & .857 & .317 & .337 & .818 \\
G-Eval \cite{geval} & \underline{\textbf{.734}} & \underline{.705} & \underline{.920} & \underline{\textbf{.589}} & \underline{.563} & .863 & .527 & .615 & .872 \\
FineSurE \cite{finesure} & .431 & .600 & .825 & .423 & .495 & .867 & --- & --- & --- \\
\rowcolor{autosummqmshade}
\textsc{AutoSumMQM} & .366 & .595 & .835 & .280 & .491 & .874 & .418 & .565 & .883 \\
\rowcolor{autosummqmshade}
\quad + MBR decoding & .464 & .641 & .843 & .343 & .497 & .884 & .502 & \underline{.615} & .899 \\
\rowcolor{autosummqmshade}
\quad + MBR distillation & .573 & .681 & .876 & .429 & .522 & .884 & \underline{\textbf{.560}} & \underline{\textbf{.623}} & .919 \\
\bottomrule
\end{tabular}
\caption{Overall quality evaluation on SummEval, SEAHORSE, and PolyTope \cite{polytope}, with meta-evaluation metrics as in Table~\ref{tab:faith}. Bold: best per column; underlined: in the top-performing significance cluster of the column (Perm-Both test \cite{pb_test}, $p<0.05$). Dashes: FineSurE unavailable (Appendix~\ref{sec:app_baselines}).}
\label{tab:overall}
\end{table*}

\begin{table}[h]
\centering
\small
\begin{tabular}{@{}lcccc@{}}
\toprule
\textbf{Metric} & \multicolumn{4}{c}{SEMA} \\
\cmidrule(lr){2-5}
& loc & type & subtype & severity \\
\midrule
Empty & .219 & .219 & .219 & .219 \\
Random & .202 & .168 & .139 & .133 \\
\midrule
\multicolumn{5}{@{}l}{\code{Gemma-4-31B-it}} \\
\textsc{AutoSumMQM} & .374 & .349 & .323 & .318 \\
\quad + MBR decoding & .381 & .351 & .327 & .323 \\
\quad + MBR distillation & .384 & .356 & .333 & .328 \\
\midrule
\multicolumn{5}{@{}l}{\code{Qwen3.5-27B}} \\
\textsc{AutoSumMQM} & .380 & .350 & .326 & .322 \\
\quad + MBR decoding & .390 & .352 & .325 & .319 \\
\quad + MBR distillation & \textbf{.433} & \textbf{.411} & \textbf{.395} & \textbf{.391} \\
\bottomrule
\end{tabular}
\caption{SEMA on PolyTope at the four granularity levels (\S\ref{sec:meta_eval}). Empty predicts no errors; Random places spans at random, with counts, lengths, and categories sampled from the greedy \code{Gemma-4-31B-it} predictions.}
\label{tab:span}
\end{table}


\section{Analysis}
\label{sec:analysis}

We analyze the annotations of greedy decoding, MBR decoding, and the distilled model for \code{Gemma-4-31B-it}; Appendix~\ref{sec:app_analysis} gives results for \code{Qwen3.5-27B}, full tables, and a case study.

\subsection{Span-Level Output Tendencies}
\label{sec:ana_tendency}

\begin{table}[h]
\centering
\small
\setlength{\tabcolsep}{2.5pt}
\begin{tabular}{@{}lrrrr@{}}
\toprule
& Human & Greedy & MBR & Distilled \\
\midrule
Errors per summary & 3.64 & 1.96 & 2.50 & 2.16 \\
Error-free summaries (\%) & 6.2 & 8.2 & 0.8 & 3.6 \\
Omission (\%) & 49.1 & 32.5 & 31.5 & 29.1 \\
Addition (\%) & 33.6 & 29.4 & 34.3 & 36.0 \\
Faithfulness (\%) & 10.7 & 22.0 & 17.7 & 17.2 \\
Critical (\%) & 55.9 & 44.6 & 35.3 & 24.4 \\
Whole Sentence (\%) & 79.9 & 49.1 & 44.6 & 48.5 \\
Locatable (\%) & -- & 100 & 82.2 & 99.8 \\
\bottomrule
\end{tabular}
\caption{Output tendencies of \code{Gemma-4-31B-it} on PolyTope. Rows below the second give shares of errors (Faithfulness $=\mathcal{C}_{\text{faith}}$; predicted penalties binned into severities, Appendix~\ref{sec:app_analysis}). Distilled: trained with MBR distillation.}
\label{tab:tendency}
\end{table}

Compared with the human annotations of PolyTope (Table~\ref{tab:tendency}), greedy decoding predicts fewer errors and more often judges summaries error-free.
MBR decoding brings the number of errors and the share of Addition closer to the human values, and the MBR distilled model partly retains this shift.
\code{Qwen3.5-27B} errs in the opposite direction, predicting far too many Omission errors, which MBR decoding reduces (Appendix~\ref{sec:app_tendency}).

All three variants mark long spans less often than humans: only about half of their errors have the Whole Sentence label (humans: 80\%), although mean span lengths are similar (Appendix~\ref{sec:app_tendency}).
All three also assign lower severity than humans, more so with MBR decoding and distillation.

Finally, 18\% of the spans predicted by MBR decoding are unlocatable, i.e., absent verbatim from the text they should quote (the source document for Omission and the summary otherwise); they may stem from the high sampling temperature and are excluded from SEMA.
The distilled model produces almost only locatable spans.

\subsection{Why MBR Decoding Has Limited Benefits for Faithfulness Evaluation}
\label{sec:ana_faith}

\begin{table}[h]
\centering
\small
\setlength{\tabcolsep}{3pt}
\begin{tabular}{@{}lrrrrrr@{}}
\toprule
& \multicolumn{2}{c}{Agree} & \multicolumn{2}{c}{Changed} & \multicolumn{2}{c}{Faith.\ $=0$} \\
\cmidrule(lr){2-3}\cmidrule(lr){4-5}\cmidrule(lr){6-7}
& faith. & overall & faith. & overall & Greedy & MBR \\
\midrule
PolyTope & 36.5 & 0.0 & 16.4 & 82.8 & 73.9 & 71.8 \\
SummEval & 44.3 & 0.4 & 18.4 & 77.4 & 71.9 & 69.1 \\
SEAHORSE & 20.1 & 0.3 & 35.1 & 83.2 & 40.7 & 36.3 \\
AggreFact & 29.5 & 0.2 & 28.7 & 80.9 & 52.4 & 49.9 \\
\bottomrule
\end{tabular}
\caption{Candidate pools of \code{Gemma-4-31B-it} (\% of summaries). Agree: all valid candidates share $\mathrm{score}_{\text{faith}}$ (faith.) or $\mathrm{score}$ (overall). Changed: the selected score differs from the greedy one. Faith.\ $=0$: no predicted faithfulness error.}
\label{tab:faith_pool_main}
\end{table}

We examine three possible reasons, using the statistics in Table~\ref{tab:faith_pool_main} and Appendix~\ref{sec:app_faith}.

First, faithfulness errors are rare, so the candidates often all have the same faithfulness score (nearly always zero), whereas they almost never agree on the overall quality score.
Consequently, the annotation selected by MBR decoding has a different faithfulness score from the greedy annotation for only 16--35\% of the summaries, compared with 77--83\% for the overall quality score.

Second, the utility mainly rewards span-level and overall quality agreement; its faithfulness term has a weight of only $\alpha_3=0.25$.
MBR decoding can therefore add faithfulness errors, lowering the share of summaries without a predicted faithfulness error (last two columns).
Since most human labels indicate no faithfulness error, these added errors may be false positives.
This effect is stronger for \code{Qwen3.5-27B} and may help explain its drop in SummEval consistency (Appendix~\ref{sec:app_faith}).

Third, the human faithfulness labels are binary (AggreFact and SEAHORSE) or dominated by ties (82\% of the SummEval consistency ratings take the maximum value), so they carry little information about fine-grained differences in faithfulness.
For overall quality, in contrast, nearly every summary has errors, so agreement among candidates can reduce noise in the predicted scores, which the finer-grained human scores can reflect.


\section{Conclusions and Future Work}
\label{sec:conclusions}

We presented \textsc{AutoSumMQM}, an LLM-based metric that brings MQM-style span-level annotation to summarization, and SEMA, which evaluates such annotations at four granularity levels.
\textsc{AutoSumMQM} is competitive with state-of-the-art metrics on faithfulness and overall quality while providing span-level error feedback.
MBR decoding generally improves overall quality evaluation and span-level agreement, and MBR distillation retains these benefits with greedy decoding and without human annotations.
Our analysis suggests that the sparsity of faithfulness errors limits the benefits of consensus-based selection, which motivates utilities tailored to sparse error types.

In future work, we will test smaller LLMs for cheaper annotation, use \textsc{AutoSumMQM} as a reward model for reinforcement learning and as a reranker, and map its error types to hallucination labels for hallucination detection benchmarks.
Beyond MBR decoding, we will adapt multi-agent MQM evaluators such as M-MAD \cite{mmad}, where LLM agents debate the annotations of each MQM dimension, to summarization.


\section*{Limitations}

First, our span-level meta-evaluation is limited by the available datasets.
PolyTope is the only public benchmark with multidimensional span-level annotations, and its human Omission annotations largely reflect reference highlights that are unavailable to our reference-free evaluator.
This mismatch limits the reliability of Omission meta-evaluation, so we exclude Omission from the main span-level results and report an exploratory evaluation only in Appendix~\ref{sec:app_omission}.
Moreover, the subset of PolyTope annotated by multiple annotators is not public, so it remains unclear how the span-level agreement of \textsc{AutoSumMQM} with human annotations compares with inter-annotator agreement.

Second, our experiments cover only English news benchmarks and two open-weight LLMs.
More challenging data in other domains and languages could lead to different conclusions, and older or very small models with weaker instruction following may fail to produce the structured annotations that \textsc{AutoSumMQM} requires.

Finally, SEMA does not explicitly consider span boundaries.
It measures agreement in error mass across character positions, so splitting or merging adjacent spans does not change the score when their attributes and mass profiles remain unchanged; a boundary offset is penalized only in proportion to the mass it moves.



\bibliography{custom}

\clearpage

\appendix
\onecolumn

\section{Full Prompt of \textsc{AutoSumMQM}}
\label{sec:app_prompt}

The complete prompt template for \textsc{AutoSumMQM} (\S\ref{sec:autosumqm}) is shown below. Placeholders in braces are filled with the five in-context examples and with the source document and summary to be evaluated.
The prompt is shown as used in our experiments, except that the instruction for error-free summaries, which originally asked for an empty list, is written here as an empty \code{errors} array in the required JSON object.
\clearpage

\begin{lstlisting}[style=prompt,basicstyle=\ttfamily\scriptsize\selectfont]
You are an annotator for the quality of text summarization. Your task is to identify every error in a summary of a news article.

Based on the source article and the summary surrounded with triple backticks, list the errors you find. For each error give:
- "subtype": the kind of error,
- "label": which part of the content it touches,
- "span": the exact text of the error, copied verbatim.
- "severity": a penalty for how much the error damages the summary, from 1 to 25.

The span must be copied character for character from the source article for Omission errors, and from the summary for every other subtype. Never paraphrase a span, and never invent text that is not present.

Error subtypes:
- Omission (Accuracy): content that is present in the source and essential to its meaning is missing from the summary. Quote the span from the source.
- Addition (Accuracy): unnecessary and irrelevant snippets from the source are included in the summary. This is over-inclusion, not invention: the text is usually present in the source. Example: a summary that carries the newswire boilerplate "hong kong ( cnn ) six people were hurt after an explosion". Quote the span from the summary.
- Inaccuracy_internal (Accuracy): terms or concepts from the source are misrepresented and thus unfaithful. Example: the source says "10 kilometers from the Exhibition Center" and the summary says "3 kilometers". Quote the span from the summary.
- Inaccuracy_external (Accuracy): the summary states content that is not in the source and is factually incorrect, i.e. hallucinated. Quote the span from the summary.
- Positive_Negative_Aspect (Accuracy): the summary reverses the polarity of the source, e.g. "push a button" becoming "do not push a button". Applies only to actions and modifiers. Quote the span from the summary.
- Duplication (Fluency): content is repeated unintentionally, e.g. "the man the man whom she saw". Quote the span from the summary.
- Word_Order (Fluency): the syntactic constituents of a sentence are in the wrong order. Quote the span from the summary.
- Word_Form (Fluency): a word has the wrong form, covering agreement, part of speech and tense-mood-aspect, e.g. "becomed" for "became". Quote the span from the summary.
- Incoherence (Coherence): the sentences of the summary do not build into an organized whole: ideas appear in a confusing order, a sentence does not follow from the one before it, or the text jumps topic without transition. Quote the sentence (or connective) where the flow breaks. Quote the span from the summary.
- Dangling_Reference (Coherence): a pronoun or definite mention that a reader of the summary alone cannot resolve, because the entity it refers to is never introduced in the summary. Quote the unresolved mention. Quote the span from the summary.
- Unintelligible (Fluency): a stretch of text that is garbled or unreadable beyond a single wrong word: sentence fragments, text cut off mid-phrase, or word salad. Quote the unreadable stretch. Quote the span from the summary.

Labels, describing which part of the content the error touches:
- Event Entity-Subject: the event body being discussed, i.e. the subject
- Event Entity-Object: a noun or noun phrase affected by the action of the predicate
- Event Relation-Predicate: an act or change of state, expressed by a verb, verbal noun, participle or gerund
- Number&Time: digits and quantities: cardinals, ordinals, fractions, decimals, and dates or durations
- Place&Name: a geographic name, administrative region or address, or the name of a real or fictional person
- Attribute: a word, phrase or clause that modifies a noun, whether adjective or noun
- Grammar Function Words: function words only: prepositions, auxiliary verbs, articles, determiners
- Whole Sentence: a set of words complete in itself, rather than one element

Only these subtype/label combinations exist; do not output any other:
- Omission: Event Entity-Subject, Event Entity-Object, Event Relation-Predicate, Number&Time, Place&Name, Attribute, Grammar Function Words, Whole Sentence
- Addition: Event Entity-Subject, Event Entity-Object, Event Relation-Predicate, Number&Time, Place&Name, Attribute, Grammar Function Words, Whole Sentence
- Inaccuracy_internal: Event Entity-Subject, Event Entity-Object, Event Relation-Predicate, Number&Time, Place&Name, Attribute, Grammar Function Words
- Inaccuracy_external: Event Entity-Subject, Event Entity-Object, Event Relation-Predicate, Number&Time, Place&Name, Attribute
- Positive_Negative_Aspect: Event Relation-Predicate, Attribute
- Duplication: Event Entity-Subject, Event Entity-Object, Event Relation-Predicate, Number&Time, Place&Name, Attribute, Grammar Function Words, Whole Sentence
- Word_Order: Event Relation-Predicate, Attribute, Grammar Function Words
- Word_Form: Event Entity-Subject, Event Entity-Object, Event Relation-Predicate, Number&Time, Place&Name, Attribute, Grammar Function Words
- Incoherence: Whole Sentence, Grammar Function Words
- Dangling_Reference: Event Entity-Subject, Event Entity-Object, Place&Name, Grammar Function Words
- Unintelligible: Whole Sentence

Judge how severe each error is and encode it in the "severity" penalty: the annotation protocol anchors 1 for a minor issue (bad word form or function words), 5 for a major issue, and 25 for a critical one that destroys the value of the summary. Intermediate values are allowed when an error sits between the anchors.

Follow the annotation guidelines:
- Report one error per entry, and report every distinct error separately, including repeated instances of the same kind.
- Tag only the offending text. Do not describe the error or suggest a correction.
- If one word carries two errors, report both separately and quote that word in each.
- If correcting one error would also fix others, report only that one error.
- Reserve Omission for source content that is essential to the meaning of the article.
- Report a coherence error once per break in the flow, quoting the sentence where the reader is lost, not every sentence that follows it.
- If the summary contains no errors, return {"errors": []}.

Answer with a single JSON object:
```json
{"errors": [{"subtype": "...", "label": "...", "span": "...", "severity": 1-25}]}
```

Here are some examples:

Example 1:
Source article:
```{demo_1_source}```
Summary:
```{demo_1_summary}```
Output:
```json
{demo_1_output}
```

Example 2:
Source article:
```{demo_2_source}```
Summary:
```{demo_2_summary}```
Output:
```json
{demo_2_output}
```

Example 3:
Source article:
```{demo_3_source}```
Summary:
```{demo_3_summary}```
Output:
```json
{demo_3_output}
```

Example 4:
Source article:
```{demo_4_source}```
Summary:
```{demo_4_summary}```
Output:
```json
{demo_4_output}
```

Example 5:
Source article:
```{demo_5_source}```
Summary:
```{demo_5_summary}```
Output:
```json
{demo_5_output}
```

Now annotate the following summary:

Source article:
```{source}```
Summary:
```{summary}```
Output:
\end{lstlisting}
\twocolumn

\section{Details of the Benchmarks}
\label{sec:app_bench}

Table~\ref{tab:bench} summarizes the benchmarks.
We describe below how each benchmark is prepared and how the meta-evaluation metrics are computed.

\begin{table}[t]
\centering
\footnotesize
\setlength{\tabcolsep}{4pt}
\begin{tabular}{@{}lrrrl@{}}
\toprule
\textbf{Benchmark} & \textbf{Rec.} & \textbf{Doc.} & \textbf{Sys.} & \textbf{Human judgment} \\
\midrule
AggreFact & 4,511 & 2,173 & 27 & binary faithfulness \\
SummEval  & 1,600 &   100 & 16 & 1--5 ratings, 4 dims. \\
SEAHORSE  & 3,871 & 1,004 &  8 & yes/no, 6 questions \\
PolyTope  & 1,223 &   145 &  9 & span-level MQM errors \\
\bottomrule
\end{tabular}
\caption{Benchmarks used for meta-evaluation: numbers of (system, document) records, documents, and systems after the preprocessing described in Appendix~\ref{sec:app_bench}.}
\label{tab:bench}
\end{table}

\paragraph{AggreFact}
Since most documents have a single summary, summary-level pairs for Acc$^{*}_{\mathrm{eq}}$ are formed within each annotation source, and system-level SPA is computed on the three sources that have at least three systems.
We remove 12 records that share a document or a summary with our in-context examples.

\paragraph{SummEval}
SummEval \cite{summeval} contains summaries produced by 16 systems for 100 CNN/DM documents, with expert ratings of coherence, consistency, fluency, and relevance.
We use the consistency rating for faithfulness and the mean of the four ratings for overall quality.

\paragraph{SEAHORSE}
SEAHORSE \cite{seahorse} asks six yes/no questions per summary.
We use the English portion of the test split, which covers three GEM datasets, and exclude the reference summaries that are included as a system.
Attribution (Q4) serves as the faithfulness judgment, and the fraction of ``yes'' among the answered questions serves as the overall judgment.
System-level SPA is computed within each GEM dataset and averaged.

\paragraph{PolyTope}
PolyTope \cite{polytope} provides span-level MQM annotations for nine systems on 150 CNN/DM documents.
Its overall judgment is the MQM score, $-(25\cdot\#\text{critical}+5\cdot\#\text{major}+1\cdot\#\text{minor})$.
Since the source texts of the same document differ slightly across systems, we recover document identity by clustering the source texts.
Five documents (45 records) are held out as in-context examples, leaving 1,223 records.
The BART system, which is annotated on only 68 documents, is excluded from system-level evaluation.

\paragraph{Common Protocol}
SPA requires a complete system-by-document matrix, so for each benchmark we take the largest complete submatrix within each block (annotation source or dataset), and average SPA over blocks.
Except for AggreFact, Acc$^{*}_{\mathrm{eq}}$ pairs summaries of the same document.
All metrics are evaluated on the same set of records; the records on which \textsc{AutoSumMQM} produces no parseable output (about 1\%) are removed for all metrics.

\paragraph{Significance Clusters}
Following the WMT23 Metrics shared task \cite{wmt23_metrics}, we compare every pair of metrics in a column of Tables~\ref{tab:faith} and~\ref{tab:overall} with the Perm-Both hypothesis test \cite{pb_test} ($p<0.05$) and derive significance clusters greedily.
Starting from the highest-scoring metric, we move down the metrics in descending order of score and assign them to the first cluster until we reach the first metric that is significantly different from any metric visited so far.
That metric starts the second cluster, and the process is repeated until every metric is assigned to a cluster.
The underlined results are those in the first, top-performing cluster.

\section{Implementation of LLM-Based Baselines}
\label{sec:app_baselines}

\paragraph{TIGERScore-13B}
We use the public checkpoint \code{TIGER-Lab/\allowbreak TIGERScore-13B} \cite{tigerscore}, a Llama-2-13B model fine-tuned on MetricInstruct.
Inference uses the official input template and greedy decoding.
We use the task instruction ``Write a summary of the text below.'' and supply the source document as input context and the candidate summary as the hypothesis.
The score is the negated sum of all predicted error penalties; we use this same scalar for both faithfulness and overall quality, without dimension-specific projection.

\paragraph{ZS and Rating}
We reproduce the ZS and Rating prompt templates of \citet{chatgpt_eval} verbatim, replacing ChatGPT with \code{Gemma-4-31B-it} or \code{Qwen3.5-27B} and using greedy decoding.

\paragraph{FineSurE}
We reproduce the three prompt templates of \citet{finesure} verbatim, replacing GPT-4o with \code{Gemma-4-31B-it} or \code{Qwen3.5-27B} and using greedy decoding.
Faithfulness is the fraction of summary sentences labeled as having no error.
For overall quality, we take the arithmetic mean of faithfulness, completeness, and conciseness; this aggregate is defined for our evaluation.
Key facts are extracted from reference summaries by the same backbone, so completeness and conciseness are evaluated only on SummEval and SEAHORSE.
AggreFact uses faithfulness only; FineSurE is not run on PolyTope because reference summaries are unavailable in our setup.

\paragraph{G-Eval}
We use the four SummEval prompts released by \citet{geval} (coherence, consistency, fluency, and relevance) verbatim, replacing GPT-4 with \code{Gemma-4-31B-it} or \code{Qwen3.5-27B}.
As in the official implementation, the prompt is given as the system message.
We pre-fill the model turn with the last line of the evaluation form (e.g., ``\code{- Coherence: }''), so that the first generated token is the score, which is the response format assumed by the official parser; without pre-filling, \code{Gemma-4-31B-it} often asks for the text to be evaluated instead of scoring it.
Faithfulness uses the consistency score.
For overall quality, we take the mean of the four dimension scores after min--max normalizing each to $[0,1]$; this aggregate is defined for our evaluation.
The prompts are reference-free, so G-Eval is evaluated on all four benchmarks; AggreFact uses consistency only.
The prompts, including their evaluation steps, were developed on SummEval, whose overall score is the mean of the four dimension ratings, as in our aggregate.

\section{Matrix-Derived versus Predicted Severity Penalties}
\label{sec:app_sev}

Table~\ref{tab:sev_variants} compares two variants of \textsc{AutoSumMQM}, both with greedy decoding.
The Matrix variant uses the original PolyTope taxonomy and predicts only the subtype, label, and span of each error.
It derives categorical severity from the severity matrix and computes summary-level scores as the negated sum of fixed penalties of 1, 2, and 2 for minor, major, and critical errors, respectively.
The Predicted variant, used in the main text, uses the extended taxonomy and additionally predicts numeric severity penalties, which are summed as in \S\ref{sec:autosumqm}.
For both variants, SEMA uses matrix-derived categorical severities and the weights in \S\ref{sec:exp_setup}.
Their SEMA scores differ because the variants produce different annotations; this comparison does not isolate the effect of score aggregation.

\begin{table}[t]
\centering
\footnotesize
\setlength{\tabcolsep}{3.5pt}
\begin{tabular}{@{}lcccc@{}}
\toprule
& \multicolumn{2}{c}{\code{Gemma-4-31B-it}} & \multicolumn{2}{c}{\code{Qwen3.5-27B}} \\
\cmidrule(lr){2-3}\cmidrule(lr){4-5}
& Matrix & Predicted & Matrix & Predicted \\
\midrule
\multicolumn{5}{@{}l}{\emph{Faithfulness}} \\
AggreFact BalAcc & .858 & \textbf{.860} & \textbf{.851} & .848 \\
AggreFact Acc$^{*}_{\mathrm{eq}}$ & \textbf{.781} & .778 & \textbf{.781} & .780 \\
AggreFact SPA & \textbf{.691} & .679 & .677 & .677 \\
SummEval $\rho$ & .587 & \textbf{.621} & .590 & \textbf{.603} \\
SummEval Acc$^{*}_{\mathrm{eq}}$ & .758 & \textbf{.818} & .770 & \textbf{.810} \\
SummEval SPA & .854 & \textbf{.914} & .845 & \textbf{.917} \\
SEAHORSE $\rho$ & .457 & \textbf{.475} & .408 & \textbf{.413} \\
SEAHORSE Acc$^{*}_{\mathrm{eq}}$ & .548 & \textbf{.553} & .538 & \textbf{.539} \\
SEAHORSE SPA & .755 & \textbf{.756} & .770 & \textbf{.778} \\
\midrule
\multicolumn{5}{@{}l}{\emph{Overall quality}} \\
SummEval $\rho$ & \textbf{.505} & .494 & .342 & \textbf{.366} \\
SummEval Acc$^{*}_{\mathrm{eq}}$ & .531 & \textbf{.611} & .556 & \textbf{.595} \\
SummEval SPA & .856 & \textbf{.895} & .753 & \textbf{.835} \\
SEAHORSE $\rho$ & .397 & \textbf{.469} & .060 & \textbf{.280} \\
SEAHORSE Acc$^{*}_{\mathrm{eq}}$ & .489 & \textbf{.544} & .435 & \textbf{.491} \\
SEAHORSE SPA & .822 & \textbf{.876} & .719 & \textbf{.874} \\
PolyTope $\rho$ & .443 & \textbf{.471} & .243 & \textbf{.418} \\
PolyTope Acc$^{*}_{\mathrm{eq}}$ & .558 & \textbf{.581} & .502 & \textbf{.565} \\
PolyTope SPA & .872 & \textbf{.929} & .778 & \textbf{.883} \\
\midrule
\multicolumn{5}{@{}l}{\emph{Span level}} \\
SEMA$_{\text{loc}}$ & .368 & \textbf{.374} & .379 & \textbf{.380} \\
SEMA$_{\text{type}}$ & .348 & \textbf{.349} & .345 & \textbf{.350} \\
SEMA$_{\text{subtype}}$ & .321 & \textbf{.323} & .323 & \textbf{.326} \\
SEMA$_{\text{severity}}$ & \textbf{.320} & .318 & .322 & .322 \\
\bottomrule
\end{tabular}
\caption{Matrix-derived versus predicted severity penalties, using the two variants described above. Both use greedy decoding. Faithfulness uses the consistency dimension of SummEval and the attribution dimension of SEAHORSE. The better result within each model is in bold.}
\label{tab:sev_variants}
\end{table}

\section{Properties of SEMA}
\label{sec:app_sema}

The following properties hold for every pair of annotations $H$ and $G$ and every level $\lambda$.
\begin{itemize}
\item \textbf{Range.} $\mathrm{SEMA}_\lambda\in(0,1]$, and $\mathrm{SEMA}_\lambda=1$ when $H=G$.
\item \textbf{Symmetry.} $A_\lambda(H,G)=A_\lambda(G,H)$, so $\mathrm{SEMA}_\lambda(H,G)=\mathrm{SEMA}_\lambda(G,H)$. This lets SEMA serve both as a meta-evaluation metric against human annotations and as an MBR utility between two candidates (\S\ref{sec:mbr}).
\item \textbf{Monotonicity across levels.} The keys are refined from one level to the next, so $\mathrm{SEMA}_{\text{loc}}\ge\mathrm{SEMA}_{\text{type}}\ge\mathrm{SEMA}_{\text{subtype}}\ge\mathrm{SEMA}_{\text{severity}}$.
\item \textbf{Empty annotations.} Two empty annotations score $1$. A non-empty prediction against an empty human annotation scores $2\varepsilon/(\lVert H\rVert+2\varepsilon)$, which decreases with the mass of the false positives but does not collapse to $0$, unlike F1 \cite{wmtqe23}.
\item \textbf{No length term.} The summary length $n$ does not appear in Eq.~\eqref{eq:sema}, so a summary does not receive a high score merely because most of its characters are error-free.
\item \textbf{Overlapping spans.} The mass profile takes the maximum weight at each position, so overlapping and nested spans are counted once.
\end{itemize}

\paragraph{Comparison with SoftF1}
SoftF1 \cite{softf1} computes a single $L_1$ distance $D=\sum_{p}\lvert m_H(p)-m_G(p)\rvert$ between the two mass profiles and sets
\begin{equation*}
P=1-\frac{D}{n+\lVert H\rVert+\varepsilon},\quad R=1-\frac{D}{n+\lVert G\rVert+\varepsilon}.
\end{equation*}
SEMA differs from SoftF1 in two respects.
First, SoftF1 does not consider error attributes, whereas SEMA replaces the distance with the key-matched agreement mass $A_\lambda$, which yields the four granularity levels.
Second, SoftF1 has the summary length $n$ in both denominators, so for a fixed distance $D$ a longer summary receives a higher score, even when the prediction misses most of the human-annotated error mass.
SEMA drops $n$ from the denominators and thus avoids this effect.

\section{Evaluation of Omission Errors}
\label{sec:app_omission}

\paragraph{Human Annotations}
PolyTope's human Omission annotations largely identify CNN/DM reference highlights not covered by the candidate summary.
After ignoring case and punctuation, 92.5\% of 2,232 human Omission spans can be found verbatim in the highlights, compared with only 16.5\% in the source documents.
In contrast, \textsc{AutoSumMQM} receives only the source document and the candidate summary and is instructed to quote Omission spans from the source document.
The human and predicted spans therefore refer to different texts and may reflect different judgments of content importance.

\paragraph{Evaluation Protocol}
We evaluate the 1,223 PolyTope summaries by aligning each predicted Omission span to the most similar highlight sentence using cosine similarity between \code{all-MiniLM-L6-v2} sentence embeddings.
An alignment is accepted when the similarity is at least 0.5; otherwise, the prediction is unmatched.
A gold unit is a highlight sentence associated with an evaluated summary and marked as omitted by at least one human annotation, giving 2,017 gold units in total.
Precision is the fraction of all predicted Omission errors whose aligned highlight is marked as omitted; unmatched predictions remain in the denominator.
Recall is the fraction of distinct gold units recovered by at least one prediction.
An oracle that supplies source sentences corresponding to human-labeled omissions provides a reference point for the alignment procedure.
Reference highlights are used only for this meta-evaluation and are never given to the evaluator.

\begin{table}[t]
\centering
\small
\setlength{\tabcolsep}{6pt}
\begin{tabular}{@{}lrr@{}}
\toprule
\textbf{Predictor} & \textbf{Precision} & \textbf{Recall} \\
\midrule
Oracle & .883 & .834 \\
\midrule
\multicolumn{3}{@{}l}{\code{Gemma-4-31B-it}} \\
Greedy & .308 & .117 \\
MBR decoding & .259 & .122 \\
Distilled & .313 & .118 \\
\midrule
\multicolumn{3}{@{}l}{\code{Qwen3.5-27B}} \\
Greedy & .193 & .480 \\
MBR decoding & .191 & .397 \\
Distilled & .214 & .453 \\
\bottomrule
\end{tabular}
\caption{Exploratory Omission evaluation on PolyTope using alignment to human-labeled omitted highlights. The oracle uses human omission information.}
\label{tab:omission_eval}
\end{table}

\paragraph{Results and Limitations}
Table~\ref{tab:omission_eval} shows limited agreement with human-labeled omissions.
Distillation changes precision only modestly for both models.
Qwen achieves higher recall while predicting many more Omission errors, but its precision remains lower than Gemma's.
These scores require caution: a prediction may identify important missing source content that the reference highlights never mention and consequently receive no credit.
The evaluation thus conflates error detection with agreement on the reference editor's content selection, while automatic alignment introduces additional uncertainty.
Because this meta-evaluation is not sufficiently reliable for the main comparison, we report it only in the appendix and exclude Omission from the main span-level results.
This is an inherent limitation of the existing dataset annotations for reference-free evaluation.
Future work could reannotate Omission errors directly in the source documents by marking content that is both important and missing from the candidate summary, providing a common basis for evaluating human and predicted spans.

\section{Details of MBR Decoding and Distillation}
\label{sec:app_mbr}

\subsection{Details of MBR Distillation}
\label{sec:app_mbr_distill}

\paragraph{Training Data}
MBR distillation requires only (source document, summary) pairs, without human error annotations.
We build a corpus of 24,870 pairs from news articles from CNN/DM \cite{cnndm,nallapati2016} and XSum \cite{xsum}, and use the same corpus for both base LLMs.
To cover summaries ranging from extractive to highly abstractive, we use four groups of summarization systems (Table~\ref{tab:seed}): 24 classic systems with outputs collected and released by SummEval, seven fine-tuned sequence-to-sequence checkpoints, three extractive methods (LEAD, TextRank \cite{textrank}, and LexRank \cite{lexrank}), and two LLMs prompted zero-shot.
The released outputs are available only for the test split of CNN/DM, while the other three groups use the training splits of CNN/DM and XSum.

\begin{table}[t]
\centering
\footnotesize
\setlength{\tabcolsep}{3pt}
\begin{tabular}{@{}>{\raggedright\arraybackslash}p{0.17\columnwidth}>{\raggedright\arraybackslash}p{0.41\columnwidth}>{\raggedright\arraybackslash}p{0.205\columnwidth}r@{}}
\toprule
\textbf{Group} & \textbf{Summarizers} & \textbf{Documents} & \textbf{Pairs} \\
\midrule
Released & 24 systems (45 variants) from LEAD-3 to BART and PEGASUS; outputs collected by SummEval & CNN/DM (test) & 8,750 \\
Fine-tuned & BART, DistilBART, and PEGASUS fine-tuned on CNN/DM or XSum, and T5-base; default decoding of each checkpoint & CNN/DM, XSum (train) & 6,187 \\
Extractive & LEAD, TextRank, LexRank; three sentences for CNN/DM and one for XSum & CNN/DM, XSum (train) & 3,685 \\
LLM & Qwen3-4B-Instruct and \code{Gemma-4-31B-it}; zero-shot, temperature 0.9 & CNN/DM, XSum (train) & 6,248 \\
\midrule
Total & & & 24,870 \\
\bottomrule
\end{tabular}
\caption{Training corpus of MBR distillation. Documents and summaries that appear in any benchmark are removed from all groups.}
\label{tab:seed}
\end{table}

\paragraph{Leakage Prevention}
The corpus must not overlap with the benchmarks, in particular because the released outputs come from the CNN/DM test split, which SummEval, PolyTope, and part of AggreFact also draw from.
We normalize every document and summary by lowercasing and removing all non-alphanumeric characters and hash the result.
We remove all documents that appear in any of the four benchmarks, matched by dataset ID or by the hash of the full normalized text or of its first 120 normalized characters (the latter also catches the truncated documents of PolyTope); this removes 1,319 documents from the released outputs.
We further remove any pair whose normalized summary appears in a benchmark, as well as empty, very short, or highly repetitive summaries and duplicate summaries of the same document.

\paragraph{DPO Pairs}
For each document--summary pair, the base LLM produces $N=64$ annotations with the sampling settings of MBR decoding (\S\ref{sec:exp_setup}), and the annotations are scored with the combined MBR score in Eq.~\eqref{eq:mbr_combined}.
The preferred and rejected annotations are the ones with the highest and lowest MBR scores, respectively.
Before training, we remove errors whose spans cannot be located verbatim in the summary (or in the source document for Omission) from both annotations, and skip records whose samples are all identical or whose preferred and rejected annotations become identical after this filtering.
This yields 22,799 preference pairs for \code{Gemma-4-31B-it} and 24,675 for \code{Qwen3.5-27B}; the gap comes from Gemma producing empty annotations for many samples at its higher temperature, in particular on LLM-generated summaries.
Note that \code{Gemma-4-31B-it} also generates part of the LLM summaries (12.6\% of the corpus), so it partly annotates its own summaries.
We hold out 10\% of the documents as a development set.

\paragraph{Training}
We run DPO with the ms-swift framework \cite{msswift} on four A100 80GB GPUs.
We train in bfloat16 precision and apply LoRA \cite{lora} to all linear modules with rank 16, $\alpha=32$, and a dropout rate of 0.05.
We train for three epochs with a global batch size of 64 using AdamW with a learning rate of $2\times10^{-5}$, warmed up over the first 5\% of the steps and then decayed to $3\times10^{-6}$ with a cosine schedule.
The DPO regularization parameter is $\beta=0.5$.
The prompt for each training instance uses the same five in-context examples as at inference time, and the preferred and rejected annotations are serialized in the same output format.

\section{Details of the Analysis}
\label{sec:app_analysis}

All statistics are computed on the 1,223 summaries of the PolyTope test set for greedy decoding, MBR decoding ($N=64$), and the distilled models of \S\ref{sec:exp_setup}.
The extended subtypes are mapped to Addition as in the meta-evaluation.
For this analysis, predicted severity penalties are binned into minor, major, and critical categories at the logarithmic midpoints between the anchors 1, 5, and 25; human annotations use their categorical severities.
A span is locatable if it occurs verbatim in the summary (in the source for Omission).
The locatability of the human spans is not comparable because PolyTope stores them tokenized, so we omit it.

\subsection{Span-Level Output Tendencies}
\label{sec:app_tendency}

\begin{figure*}[t]
\centering
\includegraphics[width=\textwidth]{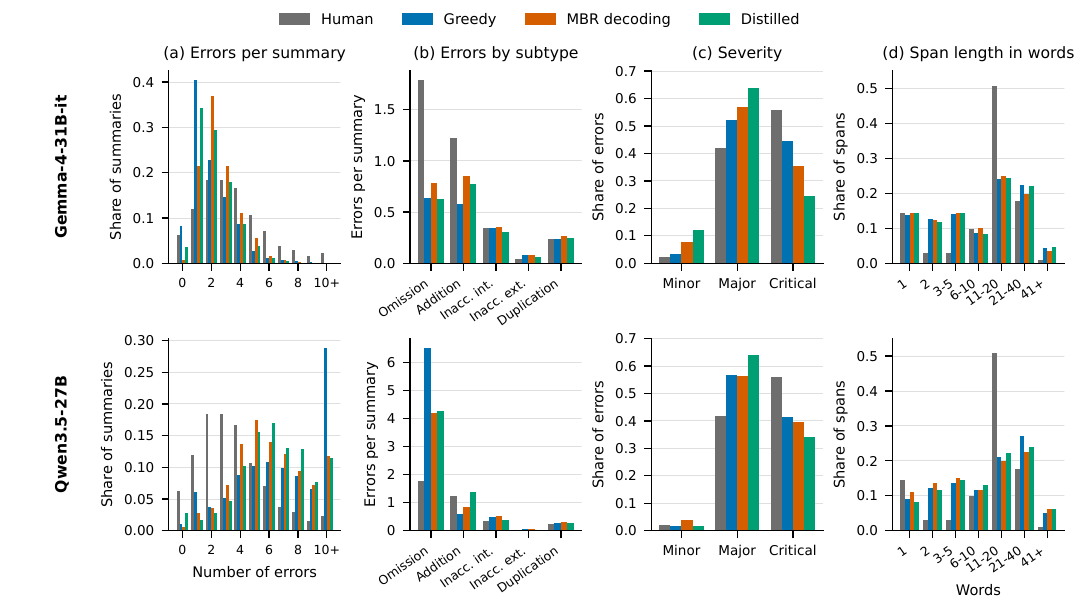}
\caption{Distributions behind Table~\ref{tab:tendency_full} on the PolyTope test set: (a) number of errors per summary, (b) errors per summary by subtype, (c) severity (predicted penalties binned to the anchors), and (d) span length in words.}
\label{fig:tendency}
\end{figure*}

Table~\ref{tab:tendency_full} extends Table~\ref{tab:tendency} with more statistics and with \code{Qwen3.5-27B}, and Figure~\ref{fig:tendency} shows the underlying distributions.
\code{Qwen3.5-27B} shows the opposite tendency to \code{Gemma-4-31B-it}: greedy decoding predicts 8.16 errors per summary, 80\% of them Omission, and the magnitude of its mean overall quality score is 1.8 times that of the human score.
MBR decoding reduces the mean number of predicted errors to 6.32 per summary and the share of Omission errors to 67\%, and the distilled model raises the share of Addition errors to 21\%, closer to the human 34\% than the annotations selected by MBR decoding.
The last three rows use a rough span match as an auxiliary measure (same subtype and either one span contains the other or the Jaccard similarity between their token sets is at least 0.5); it is not SEMA.
The summary-level faithfulness flag indicates whether a summary has at least one error in $\mathcal{C}_{\text{faith}}$.

\begin{table*}[t]
\centering
\footnotesize
\setlength{\tabcolsep}{4pt}
\begin{tabular}{@{}lrrrrrrr@{}}
\toprule
& & \multicolumn{3}{c}{\code{Gemma-4-31B-it}} & \multicolumn{3}{c}{\code{Qwen3.5-27B}} \\
\cmidrule(lr){3-5}\cmidrule(lr){6-8}
& Human & Greedy & MBR & Distilled & Greedy & MBR & Distilled \\
\midrule
Errors in total & 4,453 & 2,395 & 3,056 & 2,641 & 9,985 & 7,730 & 7,879 \\
Errors per summary & 3.64 & 1.96 & 2.50 & 2.16 & 8.16 & 6.32 & 6.44 \\
Error-free summaries (\%) & 6.2 & 8.2 & 0.8 & 3.6 & 1.1 & 0.6 & 2.9 \\
\midrule
Omission (\%) & 49.1 & 32.5 & 31.5 & 29.1 & 79.8 & 66.6 & 66.3 \\
Addition (\%) & 33.6 & 29.4 & 34.3 & 36.0 & 7.2 & 13.5 & 21.3 \\
Inaccuracy\_internal (\%) & 9.5 & 17.5 & 14.1 & 14.3 & 5.9 & 8.4 & 5.8 \\
Inaccuracy\_external (\%) & 1.0 & 4.1 & 3.1 & 2.7 & 0.9 & 1.0 & 0.5 \\
Duplication (\%) & 6.6 & 12.3 & 10.7 & 11.5 & 3.6 & 5.1 & 4.4 \\
Faithfulness subtypes $\mathcal{C}_{\text{faith}}$ (\%) & 10.7 & 22.0 & 17.7 & 17.2 & 6.9 & 9.7 & 6.4 \\
\midrule
Mean penalty per error & 16.1 & 13.4 & 11.0 & 8.9 & 13.1 & 12.0 & 11.1 \\
Critical (\%) & 55.9 & 44.6 & 35.3 & 24.4 & 41.6 & 39.7 & 34.1 \\
Minor (\%) & 2.1 & 3.4 & 7.7 & 12.0 & 1.6 & 3.9 & 1.8 \\
Mean summary-level $\mathrm{score}$ & $-58.6$ & $-26.2$ & $-27.5$ & $-19.2$ & $-106.7$ & $-76.1$ & $-71.7$ \\
Summaries with $\mathrm{score}_{\text{faith}}=0$ (\%) & 86.4 & 73.9 & 71.8 & 75.7 & 74.1 & 64.3 & 75.8 \\
\midrule
Span length in words (mean) & 13.8 & 14.0 & 13.1 & 14.1 & 15.8 & 15.0 & 15.7 \\
Span length in words (median) & 13 & 11 & 10 & 11 & 12 & 10 & 12 \\
Spans of at least 11 words (\%) & 69.6 & 50.9 & 48.3 & 51.1 & 53.3 & 48.6 & 52.5 \\
Whole Sentence label (\%) & 79.9 & 49.1 & 44.6 & 48.5 & 47.9 & 41.2 & 46.3 \\
Locatable spans (\%) & -- & 100 & 82.2 & 99.8 & 99.1 & 97.9 & 99.6 \\
Spans with non-ASCII characters (\%) & 0.2 & 0.2 & 4.6 & 0.3 & 0.9 & 0.8 & 0.8 \\
\midrule
Rough match with a human span (\%) & -- & 37.0 & 34.4 & 37.8 & 16.3 & 21.2 & 25.1 \\
Summary-level faithfulness flag: precision & -- & .451 & .438 & .475 & .461 & .353 & .473 \\
Summary-level faithfulness flag: recall & -- & .867 & .910 & .849 & .880 & .928 & .843 \\
\bottomrule
\end{tabular}
\caption{Output tendencies on the PolyTope test set for both LLMs (full version of Table~\ref{tab:tendency}). Subtype shares are over all errors; severity shares use the binning described above.}
\label{tab:tendency_full}
\end{table*}

\subsection{Case Study}
\label{sec:app_cases}

Tables~\ref{tab:case_a}--\ref{tab:case_d} show four summaries with their human annotations and the outputs of greedy decoding, MBR decoding, and the distilled model.
Each error is given as subtype/label followed by its categorical severity (human) or numeric severity penalty (predicted) in brackets and then its span; long spans are truncated with ellipses.
The cases were selected automatically among summaries whose MBR and distilled outputs are fully locatable.

\paragraph{MBR Decoding Is Not Majority Voting}
The 64 candidates of \code{Gemma-4-31B-it} contain 48.1 distinct annotations on average, the selected annotation is shared by 3.2 candidates, and it is the most frequent one for only 7.4\% of the summaries (\code{Qwen3.5-27B}: 58.2, 1.7, and 2.2\%).
The utility compares the error mass profiles and the pairwise score differences between candidate annotations, so an annotation that appears only once can be selected.
In Table~\ref{tab:case_b}, greedy decoding merges repeated sentences into one Duplication error and adds a spurious Omission. MBR decoding separates the repetitions into individual Duplication errors but predicts four such errors, compared with three in the human annotation.

\paragraph{How MBR Decoding Improves}
The typical improvements are adding errors that greedy decoding missed (Table~\ref{tab:case_a}, Gemma) and reducing over-annotation (Table~\ref{tab:case_c}, Qwen).
MBR decoding matches more human spans than greedy decoding for 17.7\% (Gemma) and 24.8\% (Qwen) of the summaries and fewer for 6.5\% and 19.5\%.
The greedy annotation appears in the pool for 67.0\% and 11.9\% of the summaries.

\paragraph{What the Distilled Model Learns}
The distilled output is identical to the MBR output for only 5.5\% (Gemma) and 0.7\% (Qwen) of the summaries, and to the greedy output for 20.8\% and 2.3\%.
The mean Jaccard similarity of the (subtype, span) sets is .421 (Gemma) and .229 (Qwen) between the distilled and MBR outputs, and .654 and .322 between the distilled and greedy outputs.
The distilled model thus rarely reproduces individual MBR annotations exactly but exhibits similar aggregate error patterns, as seen in Table~\ref{tab:tendency_full}.

\paragraph{Shared Failure}
All three inference variants miss the omission of the main event when every sentence of the summary is supported by the source document (Table~\ref{tab:case_d}).
Here, 46 of the 64 candidates are empty, so the dominant consensus fails to recover the omitted content.

\begin{table*}[t]
\centering
\footnotesize
\begin{tabular}{@{}>{\raggedright\arraybackslash}p{0.09\textwidth}>{\raggedright\arraybackslash}p{0.88\textwidth}@{}}
\toprule
Summary & the unidentified woman , believed to be between 25 and 45 years old , was discovered lying unconscious march 22 in the area near shore parkway and 26th avenue in the gravesend section of brooklyn paramedics who responded to the scene were unable to revive her and she was pronounced dead that evening investigators believe the faded body art was the name ` monique ' etched across a tattooed ribbon within a heart topped with a rose \\
\midrule
Human & Addition/Whole Sentence [major] ``paramedics who responded to the scene were unable to revive her and she was pronounced dead that evening'' \newline Addition/Whole Sentence [major] ``investigators believe the faded body art was the name ` monique ' etched across \dots'' \newline Omission/Whole Sentence [critical] ``nypd has released images of a heart tattoo with the name ` monique ' found on an unnamed \dots'' \\
Greedy & Omission/Event Relation-Predicate [25] ``new york city police have released the image of a tattoo found on the body of a woman in \dots'' \\
MBR & Addition/Whole Sentence [5] ``paramedics who responded to the scene were unable to revive her and she was pronounced dead that evening'' \newline Addition/Whole Sentence [5] ``investigators believe the faded body art was the name ` monique ' etched across \dots'' \newline Addition/Attribute [5] ``the faded body art'' \\
Distilled & Addition/Whole Sentence [5] ``paramedics who responded to the scene were unable to revive her and she was pronounced dead that evening'' \newline Addition/Whole Sentence [5] ``investigators believe the faded body art was the name ` monique ' etched across \dots'' \\
\bottomrule
\end{tabular}
\caption{Case A (\code{Gemma-4-31B-it}, PolyTope 114-6, BertExtAbs): MBR decoding adds the errors missed by greedy decoding. Human MQM score $-35$; predicted scores of greedy/MBR/distilled $-25$/$-15$/$-10$. The pool has 54 distinct annotations among 63 valid candidates; the selected one appears once and the greedy annotation does not appear.}
\label{tab:case_a}
\end{table*}

\begin{table*}[t]
\centering
\footnotesize
\begin{tabular}{@{}>{\raggedright\arraybackslash}p{0.09\textwidth}>{\raggedright\arraybackslash}p{0.88\textwidth}@{}}
\toprule
Summary & residents of new south wales warned to brace for more floods and damage . state emergency service was deluged with calls for assistance last week . state emergency service was deluged with calls for assistance last week . state emergency service was deluged with calls for assistance last week . state emergency service deluged with calls for assistance last week . \\
\midrule
Human & Addition/Whole Sentence [major] ``residents of new south wales warned to brace for more floods and damage .'' \newline Addition/Whole Sentence [major] ``state emergency service was deluged with calls for assistance last week .'' \newline Duplication/Whole Sentence [major] ``state emergency service was deluged with calls for assistance last week .'' \newline Duplication/Whole Sentence [major] ``state emergency service was deluged with calls for assistance last week .'' \newline Duplication/Whole Sentence [major] ``state emergency service deluged with calls for assistance last week .'' \\
Greedy & Duplication/Whole Sentence [25] ``state emergency service was deluged with calls for assistance last week . state emergency \dots'' \newline Word\_Form/Event Relation-Predicate [5] ``state emergency service deluged with calls for assistance last week .'' \newline Omission/Whole Sentence [25] ``with another storm predicted to hit later this week .'' \\
MBR & Duplication/Whole Sentence [15] ``state emergency service was deluged with calls for assistance last week .'' \newline Duplication/Whole Sentence [15] ``state emergency service was deluged with calls for assistance last week .'' \newline Duplication/Whole Sentence [15] ``state emergency service was deluged with calls for assistance last week .'' \newline Duplication/Whole Sentence [5] ``state emergency service deluged with calls for assistance last week .'' \\
Distilled & Duplication/Whole Sentence [20] ``state emergency service was deluged with calls for assistance last week . state emergency \dots'' \newline Word\_Form/Grammar Function Words [2] ``state emergency service deluged with calls for assistance last week .'' \newline Omission/Event Relation-Predicate [10] ``another storm predicted to hit later this week'' \\
\bottomrule
\end{tabular}
\caption{Case B (\code{Gemma-4-31B-it}, PolyTope 121-8, PtGen): the selected annotation appears once in the pool. Human MQM score $-25$; predicted scores of greedy/MBR/distilled $-55$/$-50$/$-32$. All 63 valid candidates are distinct; the greedy annotation does not appear in the pool.}
\label{tab:case_b}
\end{table*}

\begin{table*}[t]
\centering
\footnotesize
\begin{tabular}{@{}>{\raggedright\arraybackslash}p{0.09\textwidth}>{\raggedright\arraybackslash}p{0.88\textwidth}@{}}
\toprule
Summary & james robarge , 45 , from saxtons river , vermont was sentenced in court on friday morning for second-degree murder in the death of his wife kelly robarge , 42 , who disappeared from her charlestown home on june 27 , 2013 . her badly decomposed body , with her hands and head detached , was found 10 days later in unity . robarge has served nearly two years behind bars which means he could be eligible for parole in about 28 years , according to valley news . \\
\midrule
Human & Addition/Whole Sentence [major] ``her badly decomposed body , with her hands and head detached , was found 10 days later in unity .'' \\
Greedy & Omission/Event Relation-Predicate [25] ``convicted of beating his wife to death'' \newline Omission/Attribute [25] ``after she filed for divorce'' \newline Omission/Event Relation-Predicate [15] ``took into account the extent to which robarge went to conceal his wife 's killing and \dots'' \newline and 19 further Omission errors with penalties 10--15 \\
MBR & Addition/Grammar Function Words [1] ``according to valley news .'' \\
Distilled & Omission/Event Relation-Predicate [25] ``sentenced to 30 years to life in prison'' \newline Omission/Attribute [15] ``after she filed for divorce'' \newline Omission/Attribute [10] ``history of domestic violence'' \newline and 4 further Omission errors each with a penalty of 5 \\
\bottomrule
\end{tabular}
\caption{Case C (\code{Qwen3.5-27B}, PolyTope 86-5, BertExt): MBR decoding removes the over-annotation of greedy decoding. Human MQM score $-5$; predicted scores of greedy/MBR/distilled $-280$/$-1$/$-70$. All 64 candidates are distinct; the selected one appears once and the greedy annotation does not appear.}
\label{tab:case_c}
\end{table*}

\begin{table*}[t]
\centering
\footnotesize
\begin{tabular}{@{}>{\raggedright\arraybackslash}p{0.09\textwidth}>{\raggedright\arraybackslash}p{0.88\textwidth}@{}}
\toprule
Summary & chelsea manager jose mourinho has revealed that he talks to god every day , but never about football and never discusses the game with his wife . the 52-year-old father-of-two said he only prays for things in his personal life , never about the game . the former real madrid manager said that he tries his best to separate his professional and family life . \\
\midrule
Human & Duplication/Whole Sentence [major] ``the former real madrid manager said that he tries his best to separate his professional and family life .'' \newline Omission/Whole Sentence [critical] ``jose mourinho said he is proud to work with underprivileged people'' \newline Omission/Whole Sentence [critical] ``he also claims that he is essentially a ` very good person ' despite his antics'' \\
Greedy & no error \\
MBR & no error \\
Distilled & no error \\
\bottomrule
\end{tabular}
\caption{Case D (\code{Qwen3.5-27B}, PolyTope b61-10, BART): all three inference variants miss the omission of the main event. Human MQM score $-55$; all predicted scores are $0$. The pool has 19 distinct annotations among 64 candidates, 46 of which are empty.}
\label{tab:case_d}
\end{table*}

\subsection{Faithfulness Diagnostics of the Candidate Pools}
\label{sec:app_faith}

\begin{figure*}[t]
\centering
\includegraphics[width=\textwidth]{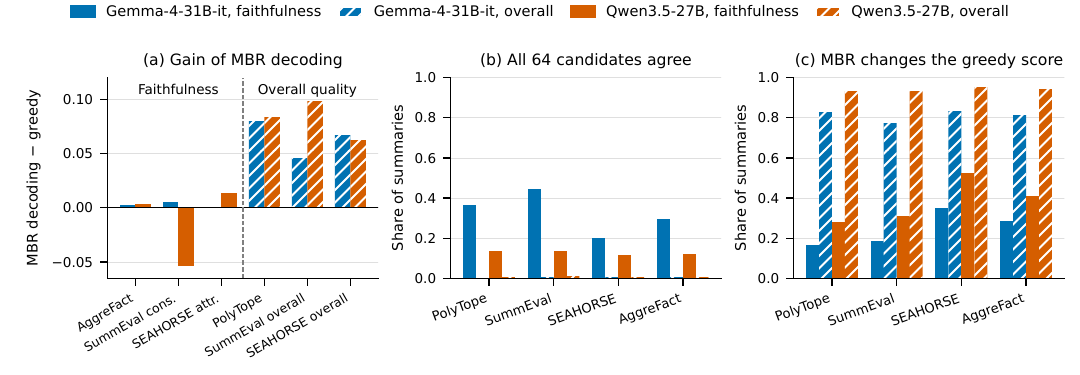}
\caption{Why MBR decoding yields limited gains in faithfulness evaluation. (a) Summary-level gain of MBR decoding over greedy decoding (BalAcc for AggreFact, Spearman's $\rho$ otherwise) on the faithfulness and overall quality benchmarks. (b) Share of summaries whose valid candidates all have the same score. (c) Share of summaries whose selected candidate has a different score from that of the greedy annotation.}
\label{fig:faith}
\end{figure*}

Table~\ref{tab:faith_pool} extends Table~\ref{tab:faith_pool_main} with results for \code{Qwen3.5-27B} and the share of the total penalty in the candidate pool attributable to $\mathcal{C}_{\text{faith}}$, and Figure~\ref{fig:faith} plots the gains from MBR decoding alongside the candidate-pool statistics.
For \code{Qwen3.5-27B}, fewer candidate pools have identical faithfulness scores, and MBR decoding lowers the share of summaries without a faithfulness error more strongly, from 72.6\% to 60.1\% on SummEval; this matches its drop on SummEval consistency ($\rho$ .603 to .550 in Table~\ref{tab:faith}).
Besides the low weight $\alpha_3=0.25$ of the faithfulness utility, errors in $\mathcal{C}_{\text{faith}}$ account for only 11--19\% of the total penalty in the pools on PolyTope and SummEval.
The human labels of the faithfulness benchmarks are coarse: AggreFact and SEAHORSE attribution are binary, and the SummEval consistency ratings take 12 distinct values with 82\% of ratings taking the maximum value.
The human scores of the overall quality benchmarks are finer: PolyTope, SummEval overall, and SEAHORSE overall take 82, 47, and 10 distinct values, and the most frequent value occurs in 14\%, 8\%, and 33\% of the summaries.

We also tested using the pool as an ensemble for Gemma, taking the mean faithfulness score of the 64 candidates instead of the score of the selected candidate.
This raises AggreFact BalAcc from .860 (greedy) and .863 (MBR decoding) to .870 and SEAHORSE attribution $\rho$ from .475 to .490, but lowers SummEval consistency $\rho$ from .621 to .567.
Computing this ensemble score requires the full candidate pool at inference time, so we do not use it in the main results.

\begin{table*}[t]
\centering
\footnotesize
\setlength{\tabcolsep}{5pt}
\begin{tabular}{@{}llrrrrrrr@{}}
\toprule
& & \multicolumn{2}{c}{All candidates agree (\%)} & \multicolumn{2}{c}{Score changed (\%)} & \multicolumn{2}{c}{$\mathrm{score}_{\text{faith}}=0$ (\%)} & Faithfulness \\
\cmidrule(lr){3-4}\cmidrule(lr){5-6}\cmidrule(lr){7-8}
Model & Benchmark & faith. & overall & faith. & overall & Greedy & MBR & penalty share (\%) \\
\midrule
\code{Gemma-4-31B-it} & PolyTope & 36.5 & 0.0 & 16.4 & 82.8 & 73.9 & 71.8 & 15.9 \\
& SummEval & 44.3 & 0.4 & 18.4 & 77.4 & 71.9 & 69.1 & 19.1 \\
& SEAHORSE & 20.1 & 0.3 & 35.1 & 83.2 & 40.7 & 36.3 & 41.3 \\
& AggreFact & 29.5 & 0.2 & 28.7 & 80.9 & 52.4 & 49.9 & 34.6 \\
\midrule
\code{Qwen3.5-27B} & PolyTope & 13.7 & 0.5 & 28.1 & 93.1 & 74.1 & 64.3 & 11.2 \\
& SummEval & 13.6 & 0.6 & 31.1 & 92.9 & 72.6 & 60.1 & 13.2 \\
& SEAHORSE & 11.3 & 0.1 & 52.3 & 95.0 & 47.9 & 31.6 & 17.3 \\
& AggreFact & 12.3 & 0.2 & 41.1 & 94.2 & 54.6 & 43.8 & 19.0 \\
\bottomrule
\end{tabular}
\caption{Faithfulness diagnostics of the $N=64$ candidate pools. ``All candidates agree'': share of summaries whose valid candidates all have the same $\mathrm{score}_{\text{faith}}$ (faith.) or $\mathrm{score}$ (overall). ``Score changed'': share of summaries whose selected candidate has a different score from that of the greedy annotation. ``Faithfulness penalty share'': share of the total penalty in the pool that comes from $\mathcal{C}_{\text{faith}}$.}
\label{tab:faith_pool}
\end{table*}

\section{Information About Use of AI Assistants}
We used ChatGPT and Gemini solely for translation and language polishing during manuscript preparation. All AI-assisted text was reviewed and revised by the authors, who take full responsibility for the final content.
\end{document}